\documentclass[10pt,twocolumn,letterpaper]{article}
\usepackage[pagenumbers]{cvpr}
\usepackage{booktabs}
\usepackage{graphicx}
\usepackage{natbib}
\usepackage{amsmath}
\usepackage{amssymb}
\usepackage{algorithm}
\usepackage{algorithmic}
\definecolor{cvprblue}{rgb}{0.21,0.49,0.74}
\usepackage[pagebackref,breaklinks,colorlinks,allcolors=cvprblue]{hyperref}
\hypersetup{pdftitle={Redraft, Don't Resample: When Test-Time Compute Scales in Generative 3D Reconstruction}}
\makeatletter
\AtBeginDocument{%
  \@ifpackageloaded{lineno}{%
    \@ifpackagelater{lineno}{2026/02/11}{%
      \@ifundefined{IfFormatAtLeastTF}{}{%
        \IfFormatAtLeastTF{2025-06-01}{%
          \RemoveFromHook{build/column/before}[lineno]%
          \AddToHook{build/column/after}{%
            \setbox\@outputbox\vbox{%
              \boxmaxdepth\@maxdepth
              \protected@write\@auxout{}{\string\def\string\@LN@column{\if@firstcolumn1\else2\fi}}%
              \box\@outputbox}}%
        }{}%
      }%
    }{}%
  }{}%
}
\makeatother
\usepackage{xcolor}
\definecolor{expectedcell}{RGB}{180,83,9}

\usepackage{placeins}
\usepackage{arydshln}
\usepackage{url}
\newsavebox{\APDmathbox}
\newcommand{\APDmathlast}[3]{%
\sbox{\APDmathbox}{$\displaystyle #2$}%
\ifdim\wd\APDmathbox>\dimexpr\linewidth-3em\relax
  \if\relax\detokenize{#3}\relax
    \typeout{APD-MATH:#1:overflow:\the\wd\APDmathbox}#2%
  \else
    \sbox{\APDmathbox}{$\displaystyle #3$}%
    \ifdim\wd\APDmathbox>\dimexpr\linewidth-3em\relax
      \sbox{\APDmathbox}{$\displaystyle #2$}%
      \typeout{APD-MATH:#1:overflow:\the\wd\APDmathbox}#2%
    \else\typeout{APD-MATH:#1:explicit:\the\wd\APDmathbox}#3\fi
  \fi
\else\typeout{APD-MATH:#1:four:\the\wd\APDmathbox}#2\fi
}
\newcommand{\APDmathlayout}[6][]{%
\begingroup
\sbox{\APDmathbox}{$\displaystyle #3$}%
\ifdim\wd\APDmathbox>\dimexpr\linewidth-3em\relax
  \sbox{\APDmathbox}{$\displaystyle #4$}%
  \ifdim\wd\APDmathbox>\dimexpr\linewidth-3em\relax
    \sbox{\APDmathbox}{$\displaystyle #5$}%
    \ifdim\wd\APDmathbox>\dimexpr\linewidth-3em\relax
      \APDmathlast{#2}{#6}{#1}%
    \else\typeout{APD-MATH:#2:three:\the\wd\APDmathbox}#5\fi
  \else\typeout{APD-MATH:#2:two:\the\wd\APDmathbox}#4\fi
\else\typeout{APD-MATH:#2:single:\the\wd\APDmathbox}#3\fi
\endgroup}
\usepackage{float}
\makeatletter
\def\apd@cref@first#1#2#3#4#5\@nil{#1}
\def\apd@cref@second#1#2#3#4#5\@nil{#2}
\AtBeginDocument{%
  \@ifundefined{cref@getref}{}{%
    \def\cref@getref#1#2{%
      \expandafter\let\expandafter#2\csname r@#1@cref\endcsname
      \expandafter\expandafter\expandafter\def
        \expandafter\expandafter\expandafter#2%
        \expandafter\expandafter\expandafter{%
          \expandafter\apd@cref@first#2{}{}{}{}\@nil}%
    }%
    \def\cpageref@getref#1#2{%
      \expandafter\let\expandafter#2\csname r@#1@cref\endcsname
      \expandafter\expandafter\expandafter\def
        \expandafter\expandafter\expandafter#2%
        \expandafter\expandafter\expandafter{%
          \expandafter\apd@cref@second#2{}{}{}{}\@nil}%
    }%
  }%
}
\makeatother

\title{Redraft, Don't Resample: When Test-Time Compute Scales in Generative 3D Reconstruction}
\author{Xinrun Li$^{1}$\quad Jianyun Xu$^{2}$\quad Xingliang Liu$^{2}$\quad Xianming Zeng$^{2}$\\
Su Wang$^{3}$\quad Varun Ojha$^{4}$\quad Yang Long$^{1}$\\[4pt]
{\normalsize $^{1}$Durham University\quad $^{2}$Hello TransTech\quad $^{3}$NVIDIA\quad $^{4}$Newcastle University, UK}}
\date{}
\begin{document}
\maketitle
\begin{abstract}
Generative 3D reconstruction completes geometry that the input never shows, from a single image of an object to a multi-view capture of a real room.
Its structural errors, such as a missing leg or an extra slab, look plausible until the output is laid over the images.
Language models reliably improve when they spend more inference compute to check and revise an answer, but this test-time scaling has not been studied systematically in generative 3D reconstruction.
We compare resampling with selection, noise search, test-time alignment and VLM judges at matched generator calls against ground-truth geometry, on SAGE objects with SAM~3D and Hunyuan3D-2 and on SAGE and ScanNet++ rooms with GenRecon.
On SAM~3D, selecting among samples saturates after a few samples.
The generator's prior rarely holds a much better structure, and a VLM judge is near chance between samples, which differ mostly in small errors spread over the surface.
We propose Redraft, which spends this compute on edits instead of samples.
A VLM edits the generator's sparse structure, the frozen second stage decodes each edit, and the VLM reviews the result against the image before keeping it or rolling back.
On 100 SAGE objects at 16 generator calls, Redraft with gpt-6-astra raises full-surface F-score at 5\,cm from 60.8 to 73.0, 5.6 points above the strongest method without a VLM.
The same VLM choosing among samples scores 10.5 points below Redraft, so the gain comes from the structures Redraft decodes.
On 30 test rooms, including six real scans, Redraft is the only method that significantly improves on the room generator's output.
The protocol and code of all compared methods will be released; interactive results and session replays are at \href{https://xr-lee.github.io/redraft-demo/}{\mbox{\texttt{xr-lee.github.io/redraft-demo}}}.

\end{abstract}

\section{Introduction}
\label{sec:introduction}
\begin{figure}[t]
\centering
\includegraphics[width=\linewidth]{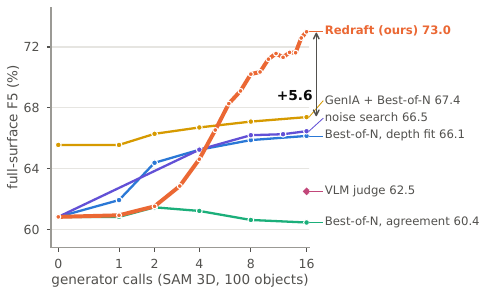}
\caption{\textbf{Redraft with gpt-6-astra against resampling.} Full-surface F-score at 5\,cm (F5) on 100 SAGE objects against generator calls. Resampling levels off after a few samples for any score or search. Redraft, shown after $n$ of its 16 iterations, ends 5.6 points above the strongest method without a VLM (arrow). The same VLM judging samples scores below resampling (diamond).}
\label{fig:teaser}
\end{figure}

Simulation-ready scenes for embodied AI~\cite{xia2026sage} and real-to-sim pipelines~\cite{grase2026} need complete geometry.
Their input ranges from a single image of an object to a high-coverage capture of a real room, and even there occlusion hides parts of the objects.
Generative 3D reconstruction fills these gaps.
Object generators work from one image~\cite{sam3d2025,zhao2025hunyuan3d}, and scene reconstructors such as GenRecon bring generative priors to multi-view captures~\cite{genrecon2026}.
These generators make structural and spatial errors.
A chair loses a leg and falls over in a simulator, a cabinet gains a slab and no longer opens, and a table comes out at the wrong size or depth and collides with its neighbours.
Each output looks plausible, so such errors show only against the input images (\cref{fig:qual}).
Reconstruction usually runs offline, so extra compute at test time can improve a frozen generator without retraining on scarce 3D data.
The question is how to spend that compute.

Language models answer it with test-time scaling.
They sample many answers and select one by a verifier or by agreement~\cite{cobbe2021verifiers,wang2022selfconsistency,brown2024monkeys}, search under a verifier~\cite{snell2024scaling}, adapt the model to the test input~\cite{akyurek2025ttt}, ask a model to judge~\cite{zheng2023judging}, or revise an answer with feedback~\cite{madaan2023selfrefine}.
In 3D, prior work has tried noise search for text-to-3D diffusion~\cite{its3d2025}, test-time alignment of a reconstruction prior~\cite{esposito2026genia}, VLM judges of 3D outputs~\cite{wu2024gpteval3d,li2026verifier3d} and agents that reconstruct or edit 3D content~\cite{gator2026,grase2026}.
Each was reported with its own generator, budget and score.
To our knowledge, none has been compared against ground-truth geometry at matched generator calls.

We run that study (\cref{sec:tts}).
A method's \emph{proposal} is where its candidates come from, and its \emph{score} is how it picks among them.
The \emph{coverage} of a method is the best candidate it produces by ground truth, and its \emph{selection gap} is what its choice gives up.
We compare methods at the same number of generator calls, each a decoding by the generator's second stage.
We test on 100 objects from 25 SAGE rooms~\cite{xia2026sage} with SAM~3D and Hunyuan3D-2, and on rooms with GenRecon~\cite{genrecon2026}.
On SAM~3D, picking the sample that best fits the estimated depth raises the full-surface F-score at 5\,cm (F5) from 60.8 to 66.1 with 16 samples, and 64 samples do no better.
Resampling thus saturates early.
Noise search, test-time alignment and a VLM that chooses the input view do not remove this saturation.

These results point at both parts of resampling (\cref{fig:budget}c).
For the proposal, even the best of 64 samples picked by ground truth reaches only 75.8.
For the score, a VLM judge is near chance between samples within five points of F5 and picks the better one in 51\% of such pairs.
Selecting among samples cannot return structures that the prior rarely produces.
Redraft produces such structures by editing instead of resampling (\cref{sec:redraft,fig:workflow}).
A VLM edits the generator's sparse structure with a few voxel tools, and the frozen second stage decodes each edit.
The VLM then reviews the result against the input image and accepts it, continues, rejects it or rolls back.
Redraft needs no training.
It applies to two-stage generators whose first stage produces an editable structure, and we use it with SAM~3D and GenRecon.

On the 100 objects, at 16 generator calls, Redraft raises F5 from 60.8 to 73.0, 5.6 points above the strongest method without a VLM (\cref{tab:main,fig:budget}).
As a judge among the samples, the same VLM scores 10.5 points below Redraft.
Random edits of the same size, decoded the same way, fall below the generator's output, and meshing the VLM's edits directly loses most of the gain (\cref{tab:roles}).
Redraft thus needs both the VLM's edits and the decoder.
On 30 test rooms, including six real scans, Redraft is the only method that significantly improves on GenRecon's output (\cref{tab:room}).

Our contributions are:
(1) to our knowledge, the first study of test-time compute in generative 3D reconstruction that compares methods at matched generator calls against ground-truth geometry and diagnoses them by coverage and selection gap.
Resampling is bounded by the generator's prior, and choosing among its samples cannot recover more, even with a VLM, because the samples differ mostly in small, spread-out errors on which the VLM judge is near chance;
(2) Redraft, a training-free method that spends test-time compute on edits of the generator's sparse structure.
A VLM edits the structure and reviews each result against the image, and the frozen second stage decodes every edit into a surface the generator can produce;
(3) evidence on SAGE objects, real SA-3DAO photographs, and SAGE and ScanNet++ rooms that Redraft improves F5 over every method without a VLM at the same budget and is the only method significantly above the room generator's output.

\section{Related Work}
\label{sec:related}
\paragraph{Test-time scaling in language models.}
Repeated sampling with a verifier or with agreement turns inference compute into accuracy~\cite{cobbe2021verifiers,wang2022selfconsistency,brown2024monkeys}.
How compute is best split between search and revision depends on the difficulty of the problem and the quality of the verifier~\cite{snell2024scaling}.
The verifier bounds resampling.
With an imperfect verifier, more samples stop helping~\cite{stroebl2024limits}, and a judge that scores well can still pick badly in Best-of-$N$~\cite{landesberg2026judgebon,zhou2025jetts}.
Process verifiers~\cite{lightman2024verify}, learned selectors~\cite{toshniwal2026genselect}, LLM judges~\cite{zheng2023judging} and revision with feedback~\cite{madaan2023selfrefine,shinn2023reflexion} are further strategies, and agents extend them to multi-step tool use~\cite{zhu2025ttsagents,kapoor2024agents}.

\paragraph{Test-time compute for 3D generation.}
For diffusion models, search over the initial noise under a verifier beats adding denoising steps~\cite{ma2025inference}.
ITS3D applies such search to text-guided 3D diffusion~\cite{its3d2025}, and ShapeGen keeps the best of several seeds under an auxiliary evaluator~\cite{li2025shapegen}.
VLM3D uses an open VLM's yes/no log-odds as a differentiable critic for text-to-3D, in score distillation and in guided sampling~\cite{bai2026vlm3d}.
It checks renders against a prompt rather than an input image and needs a gradient that closed VLMs do not expose, so our adaptation is in the supplementary only.
GTA generates a 3D world from one image by video diffusion, geometry first and appearance second, and scales test-time compute for perceptual quality~\cite{zhu2026gta}.
GenIA aligns a reconstruction prior with the observed image at test time~\cite{esposito2026genia}, and Coarse3D controls the sparse structure of an image-to-3D generator~\cite{wang2026coarse3d}.
Each of these methods reports one strategy on one generator.
We compare them under one budget against ground truth on reconstruction tasks, and Redraft spends that budget on edits of the generator's structure.

\paragraph{VLMs as judges and agents for 3D.}
VLMs rate text-to-3D outputs in agreement with people~\cite{wu2024gpteval3d}.
Yet judge protocols for single-image 3D are biased and costly~\cite{asaria2026judging,asaria2026crossjudge}, VLMs miss fine visual detail~\cite{rahmanzadehgervi2024blind}, and generative verification needs grounding in 3D~\cite{li2026verifier3d}.
Agents reconstruct objects and scenes from casual images and video~\cite{gator2026,grase2026}, write and edit graphics programs by comparing their renders with a target~\cite{yin2026viga,kabisov2026cadreasoner,gao2026codebench,liu2026harnessbench}, and edit shapes through primitive proxies that a generator then follows~\cite{sella2026proxe}.
We do not compare against these agents or Coarse3D because they act through graphics programs, primitive proxies or one-time conditioning.
Redraft instead revises the generator's own structure and lets its frozen second stage decode every edit, whereas VLM3D guides the sampling of one output and Coarse3D conditions the structure once.
GATOR~\cite{gator2026} also reviews renders and reverts edits, but it scripts changes to the generated mesh.
Our closest test of that design meshes Redraft's edits directly and loses most of the gain (\cref{sec:experiments}).

\paragraph{Generative reconstruction.}
Structured-latent generators decode a sparse occupancy structure into a mesh~\cite{xiang2024trellis,xiang2025trellis2}.
SAM~3D follows this design for objects in images~\cite{sam3d2025}, while Hunyuan3D-2 generates shapes from a vector set~\cite{zhao2025hunyuan3d}.
GenRecon and WorldRecon complete rooms from multi-view images with generative priors~\cite{genrecon2026,worldrecon2026} on top of feed-forward geometry~\cite{wang2025vggt}.
We keep these generators frozen and study only how test-time compute is spent.

\section{Test-Time Scaling in Generative 3D Reconstruction}
\label{sec:tts}
\paragraph{Setting.}
An observation $O=(I,m,D,c)$ holds an input image $I$, an instance mask $m$, the camera $c$ and a depth map $D$ estimated by a feed-forward model~\cite{wang2025vggt}.
SAM~3D and GenRecon have two stages.
A structure stage samples a sparse occupancy $S\sim p_\theta(S\mid O)$, and a frozen decoder returns a mesh $M=g_\phi(S,O)$.
For SAM~3D, $S$ is the object's $64^3$ grid~\cite{sam3d2025}. For GenRecon, a room is a set of chunks, and $S_k$ is the object structure of chunk $k$~\cite{genrecon2026}.
GenRecon's learned corrector resamples each detected object's structure in the context of its chunk.
Hunyuan3D-2 has no separate structure stage, so we can resample but not edit it~\cite{zhao2025hunyuan3d}.
The quality $Q(M)$ of a mesh is its F-score at 5\,cm against the ground-truth surface, and ground truth is used only for $Q$.

\paragraph{Budget.}
A test-time method $\pi$ interacts with the generator and returns one mesh $M_\pi(n)$ after $n$ generator calls.
One call is one decoding by the second stage, and $n$ is the generator-call budget.
The \emph{scaling curve} of $\pi$ is the mean $\bar Q_\pi(n)$ over objects, and we ask when this curve keeps rising.
Best-of-$N$ spends $n=N$ calls on samples beyond the generator's output $M_0$, and Redraft spends them on $n$ iterations of one decoded edit each (\cref{sec:redraft}).
This budget does not equalise total compute, since Redraft also pays for VLM calls.
We therefore report GPU time and the VLM API cost in dollars separately.
As a control, a VLM judge gives resampling the same VLM over the same samples.

\paragraph{Proposal and score.}
Every method approximately solves

\begin{equation}
\ifdefined\APDmathlayout
\APDmathlayout{eq:map}{\hat S=\operatorname*{arg\,max}_{S}\; p(O\mid S)\,p_\theta(S\mid O),}{\begin{aligned}
&\hat S \\ 
&\quad{}=\operatorname*{arg\,max}_{S}\; p(O\mid S)\,p_\theta(S\mid O),
\end{aligned}}{\hat S=\operatorname*{arg\,max}_{S}\; p(O\mid S)\,p_\theta(S\mid O),}{\hat S=\operatorname*{arg\,max}_{S}\; p(O\mid S)\,p_\theta(S\mid O),}
\else \hat S=\operatorname*{arg\,max}_{S}\; p(O\mid S)\,p_\theta(S\mid O),
\fi
\label{eq:map}
\end{equation}

where $p_\theta(S\mid O)$ is the generator's image-conditioned prior over structures and $p(O\mid S)$ is how well the decoded structure explains the observation.
No method can evaluate $p(O\mid S)$ exactly.
Because the prior already conditions on $O$, the product is a heuristic objective rather than a posterior.
Methods differ only in the \emph{proposal} $q$ that gives their candidate structures and the \emph{score} $v$ that stands in for $p(O\mid S)$ (\cref{tab:taxonomy}).
Best-of-$N$ draws candidates independently from the prior $p_\theta(S\mid O)$ and scores them without a VLM.
\emph{Depth fit} measures how well the visible surface fits the estimated depth, and \emph{agreement} is the mean similarity to the other candidates~\cite{eikema2020map,wang2022selfconsistency}.
On rooms we also use a \emph{trained verifier}, a ranker trained on candidate chunks of GenRecon.
The other methods differ as listed in \cref{tab:taxonomy}.
In Redraft, the proposal depends on the current state and on the VLM's review.

\begin{table}[t]
\centering
\scriptsize
\setlength{\tabcolsep}{3pt}
\begin{tabular}{@{}lll@{}}
\toprule
Method & Candidates (proposal $q$) & Choice (score $v$) \\
\midrule
Best-of-$N$~\cite{li2025shapegen} & independent samples of $S$ & depth fit, agreement, verifier \\
Noise search~\cite{ma2025inference,its3d2025} & samples near the best noise & depth fit \\
GenIA~\cite{esposito2026genia} & input-aligned samples & none, or as above \\
VLM input selection & samples of the chosen input & depth fit \\
VLM judge~\cite{wu2024gpteval3d,li2026verifier3d} & independent samples of $S$ & VLM, pairwise \\
Parallel edits & independent VLM edits of $S$ & depth fit or VLM \\
\textbf{Redraft} (ours) & sequential VLM edits of $S$ & VLM review, rollback \\
\bottomrule
\end{tabular}
\caption{The test-time methods we compare, each described by its proposal and its score (\cref{sec:tts}). All methods start from the generator's output and spend 16 generator calls, except GenIA, which spends refinement iterations. Edits change the sparse structure $S$, and the frozen second stage decodes each edit. Parallel edits are an ablation, and the trained verifier is used on rooms only.}
\label{tab:taxonomy}
\end{table}

\paragraph{Coverage and selection.}
Let $\mathcal{M}_\pi(n)$ be the set of meshes that $\pi$ has decoded within $n$ calls, including the generator's output it starts from.
As in repeated sampling for language models~\cite{brown2024monkeys,stroebl2024limits}, the \emph{coverage} of $\pi$ is the best of these meshes by ground truth, and its \emph{selection gap} is what its own choice gives up:

\begin{equation}
\ifdefined\APDmathlayout
\APDmathlayout{eq:gap}{C_\pi(n)=\mathbb{E}\Big[\max_{M\in\mathcal{M}_\pi(n)}Q(M)\Big],\qquad G_\pi(n)=C_\pi(n)-\bar Q_\pi(n).}{\begin{aligned}
C_\pi(n)&=\mathbb{E}\Big[\max_{M\in\mathcal{M}_\pi(n)}Q(M)\Big], \\ 
&\quad{}\qquad G_\pi(n)=C_\pi(n)-\bar Q_\pi(n).
\end{aligned}}{\begin{aligned}
&C_\pi(n) \\ 
&\quad{}=\mathbb{E}\Big[\max_{M\in\mathcal{M}_\pi(n)}Q(M)\Big], \\ 
&\quad{}\qquad G_\pi(n)=C_\pi(n)-\bar Q_\pi(n).
\end{aligned}}{\begin{aligned}
&C_\pi(n) \\ 
&\quad{}=\mathbb{E}\Big[\max_{M\in\mathcal{M}_\pi(n)}Q(M)\Big], \\ 
&\quad{}\qquad G_\pi(n) \\ 
&\quad{}=C_\pi(n)-\bar Q_\pi(n).
\end{aligned}}
\else C_\pi(n)=\mathbb{E}\Big[\max_{M\in\mathcal{M}_\pi(n)}Q(M)\Big],\qquad G_\pi(n)=C_\pi(n)-\bar Q_\pi(n).
\fi
\label{eq:gap}
\end{equation}

For Best-of-$N$, $C_\pi(N)$ is the oracle that picks the best of the samples by ground truth.
A scaling curve stops rising either because the candidates stop improving, so that $C_\pi$ is flat, or because the score cannot find the better candidates, so that $G_\pi$ grows.
Resampling can only reach structures on which the prior places mass, so its coverage is bounded by $p_\theta(S\mid O)$ whatever its score.
A proposal that edits $S$ is not limited to the prior's support, although its tools and the decoder limit what it can produce.
Its gain then depends on whether the score can tell a better structure from a worse one (supplementary Sec.~C).

\paragraph{Protocol.}
SAGE provides synthetic indoor rooms with complete ground-truth surfaces~\cite{xia2026sage}.
The object test set holds 100 furniture-scale objects, four from each of 25 SAGE test rooms and balanced over five category groups, with rendered input images, masks and estimated depth from the room's camera path (supplementary Sec.~A).
The room test set holds 30 rooms, 24 from SAGE and six real ScanNet++ scans~\cite{yeshwanth2023scannetpp}.
F5 and F2 are F-scores at 5 and 2\,cm between 200{,}000 area-weighted surface samples.
We score meshes in the pose the method returns, without registration, because in a reconstructed scene an object's placement and size are part of its geometry.
The \emph{full} score uses the whole object surface and the \emph{visible} score the part seen from the reference view under scene occlusion.
The tables compare two methods by the paired difference of their means, with a 95\% interval from a room-cluster bootstrap with 10{,}000 resamples.
Every difference in the text is significant, meaning that its interval excludes zero, unless we call it not significant or call the methods on par.
We count an object as \emph{worse} when its F5 drops more than five points below the generator's output.
Failures count as outputs.

\section{Redraft}
\label{sec:redraft}
\begin{figure*}[t]
\centering
\includegraphics[width=\linewidth]{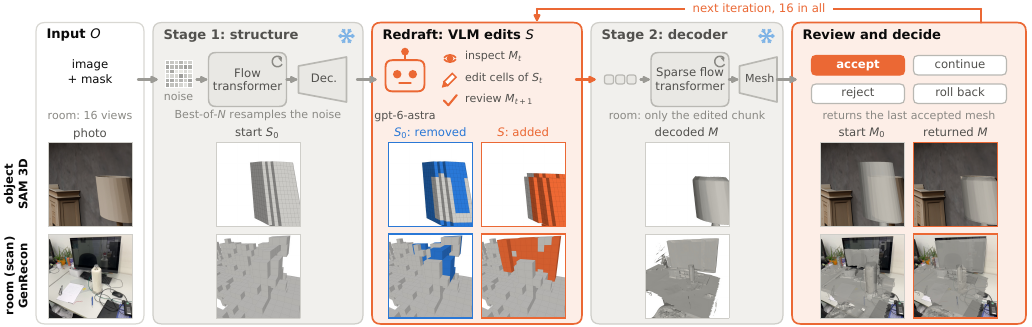}
\caption{\textbf{Redraft on both generators.} Each generator samples a sparse structure $S$ from the input $O$ in stage 1 and decodes it into a mesh in stage 2. Both stages stay frozen (gray, snowflake), and Best-of-$N$ resamples stage 1. Redraft's VLM (orange) instead edits $S$, stage 2 decodes every edit, and the VLM reviews the new mesh over the image before it accepts, continues, rejects or rolls back. Each row shows one selected run in the input camera, from its start $S_0$ to the state it returns, with the cells it removes in blue and adds in orange. In the SAM~3D run the VLM lowers and narrows a lamp's shade, and in the GenRecon run it rebuilds a monitor as a flat panel.}
\label{fig:workflow}
\end{figure*}

\paragraph{State and actions.}
Redraft keeps a state $s_t=(S_t,M_t,\mathcal{A}_t)$ that holds the current structure, its decoded mesh and the accepted iterations, and starts from the generator's output $S_0$ and $M_0$ (\cref{fig:workflow}).
In each iteration, the VLM sees the input image with $M_t$ drawn over it in the reference camera, and renders of $M_t$ from free views.
With projection tools based on the estimated depth, it maps structure cells to pixels and back.
The VLM then chooses an edit $a_t$ from a small tool set that moves or scales the occupied cells inside a box, deletes the cells in a box, or adds the surface of a box, ellipsoid, cylinder or cone, or of a tube swept along a polyline.
The frozen second stage decodes the edited structure $S_{t+1}=a_t(S_t)$ into $M_{t+1}=g_\phi(S_{t+1},O)$.
Decoding turns a coarse voxel edit back into a surface the generator can produce, and the VLM never writes the surface itself.
An \emph{iteration} is one decoded edit, hence one generator call, and can take several VLM turns.
After deleting or moving a box of 5--15\% of the cells, the decoded voxels keep an IoU of 0.93 with the edited structure, so the decoder follows the edits (supplementary Sec.~B).

\paragraph{Review.}
After every decoding, the VLM sees the new mesh over the input image and from free views, beside the last accepted mesh.
It then accepts the new mesh, continues editing it without accepting it, rejects it, or rolls back to any earlier iteration, where iteration 0 is the start.
This review is Redraft's score in the sense of \cref{eq:map}.
It compares rendered candidates with the image, can inspect parts the depth map does not constrain, and acts on every candidate before the next proposal.
Accepting does not end a run.
Every run spends its 16 iterations and returns the last accepted mesh, so Redraft has an output and a scaling curve at every $n$.

\paragraph{Budget and safeguards.}
A run has at most 16 iterations under fixed time and cost limits.
The VLM is gpt-6-astra.
It receives one generic instruction that names no object class, part or repair, and the instruction and tools are the same for all objects (supplementary Sec.~B).
The generator's output is always accepted as iteration 0, so a run that never improves returns the generator's output.
The VLM never sees ground truth, evaluation scores or the outputs of other methods.

\paragraph{Rooms.}
For a GenRecon room the structure is a set of chunks, 9.8 per room on average (2 to 19).
Each chunk holds a \emph{shell} of walls and floor and a set of objects, and Redraft edits the objects.
It starts from the room generator's output, receives the chunks ranked by depth-fit residual (supplementary Sec.~B), and edits one chunk at a time.
Only the edited chunk is decoded again, so all other chunks stay exactly as they were.
In the review, the VLM sees the room's reference view and free views of the chunk.

\section{Experiments}
\label{sec:experiments}
\paragraph{Methods and budget.}
All object-level methods start from the same output of each generator and spend 16 generator calls (\cref{tab:taxonomy}).
Best-of-16 draws 16 more samples and picks one of the 17 candidates by depth fit or by agreement (\cref{sec:tts}).
Noise search spends its 16 calls in four rounds of four candidates.
Each round draws its candidates around the initial noise of the best candidate so far.
GenIA aligns the frozen SAM~3D with the input during sampling and then refines a per-object latent, a decoder adapter and the pose for $K$ iterations.
GenIA + Best-of-16 runs GenIA on each of the 16 samples before picking one.
Redraft is run twice per object, once from SAM~3D's output and once from GenIA's output.

\subsection{When does test-time compute scale?}
\begin{figure*}[t]
\centering
\includegraphics[width=\textwidth]{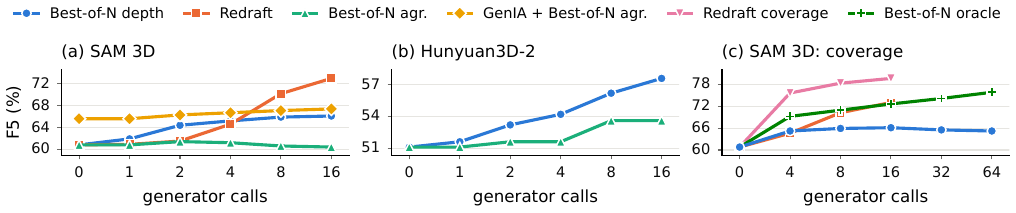}
\caption{\textbf{Scaling curves} of full-surface F5 (\%) against generator calls on 100 SAGE objects. (a)~SAM~3D: Best-of-$N$ by depth fit (depth) and by agreement (agr.), GenIA + Best-of-$N$ by agreement, and Redraft after $n$ iterations. (b)~Hunyuan3D-2: resampling still rises at 16 calls. (c)~Coverage (\cref{eq:gap}) and returned F5 of Redraft and of Best-of-$N$ ($N \le 64$), whose coverage is its ground-truth oracle. The vertical distance between a method's curves is its selection gap.}
\label{fig:budget}
\end{figure*}

On SAM~3D, depth-fit selection raises full-surface F5 from 60.8 to 65.2 with four samples and to 66.1 with 16 (\cref{fig:budget}a).
The last twelve samples add no significant gain, and 64 samples return 65.2 (\cref{fig:budget}c).
Selection by agreement returns 60.4, on par with the generator's output, so on this generator the choice of selection score matters more than the number of samples.
Noise search returns 66.5, on par with independent samples picked the same way.
Test-time alignment lifts the whole curve without changing its shape.
GenIA + Best-of-16 by agreement rises from 65.6 to 67.4, again with no significant gain after the fourth sample.
On Hunyuan3D-2, depth-fit selection still gains 3.4 points after the fourth sample (\cref{fig:budget}b), so we claim saturation for SAM~3D only.

\paragraph{Why resampling stalls.}
Resampling is limited both in what its proposal reaches and in what its score finds (\cref{fig:budget}c).
Picking the best of the 17 Best-of-16 candidates by ground truth gives 72.6, and with 64 samples this oracle reaches only 75.8, so the prior rarely holds a much better structure.
Depth fit gives up 6.4 points of this oracle at 16 samples, and even the VLM judge is near chance between samples.
It picks the better of two in 51\% of the pairs whose F5 differs by less than five points, and in 65\% of the pairs whose F5 differs by more than ten (supplementary Sec.~C).

\paragraph{Redraft keeps rising.}
Redraft overtakes Best-of-16 by depth fit after five iterations and GenIA + Best-of-16 after six (\cref{fig:budget}a).
It is significantly above depth-fit selection from $n = 8$ on, and its last eight iterations add 2.8 points.

\paragraph{Where Redraft's gain comes from.}
Although Redraft never sees ground truth, it is on par with the 16-sample oracle (\cref{tab:main}).
Its coverage reaches 79.6 after 16 iterations, above the 64-sample oracle.
Its review gives up about as much as depth fit, 6.6 points against 6.4 (\cref{fig:budget}c).
Redraft's advantage therefore comes from the meshes it decodes.

\begin{table*}[t]
\centering
\scriptsize
\setlength{\tabcolsep}{3.4pt}
\caption{Test-time methods on the 100 SAGE objects (25 rooms) at 16 generator calls. F5, F2: full-surface F-score (\%) at 5 and 2\,cm; vis.: visible-surface F5; CD: mean full-surface Chamfer distance (cm); $\uparrow$/$\downarrow$: higher/lower is better. $\Delta$: paired difference to the generator's output in points, with a 95\% room-cluster interval. Worse: objects whose F5 drops more than five points below the generator's output (oracles whose pool holds that output cannot make an object worse). GenIA alone spends $K$ refinement iterations instead of generator calls; GenIA + Best-of-16 uses $K = 100$. Oracle rows below the dashed line pick by ground truth and serve as a reference.}
\label{tab:main}
\ifdefined\APDgridbox\else\newsavebox{\APDgridbox}\fi
\sbox{\APDgridbox}{%
\begin{tabular}{@{}llclclccc@{}}
\toprule
Family & Method & F5$\uparrow$ & $\Delta$ F5$\uparrow$ & F2$\uparrow$ & $\Delta$ F2$\uparrow$ & vis.$\uparrow$ & CD$\downarrow$ & Worse$\downarrow$ \\
\midrule
\multicolumn{9}{@{}l}{\emph{Generator: SAM~3D~\cite{sam3d2025}}} \\
-- & Generator output & 60.8 & -- & 34.9 & -- & 54.8 & 6.8 & -- \\
Best-of-$N$ & depth fit & 66.1 & $+5.3$ $[+2.2, +8.4]$ & 38.5 & $+3.6$ $[+1.4, +5.8]$ & 63.3 & 6.1 & 16 \\
Best-of-$N$ & agreement & 60.4 & $-0.4$ $[-3.0, +2.0]$ & 35.0 & $+0.1$ $[-1.8, +1.8]$ & 55.3 & 6.9 & 20 \\
Test-time alignment & GenIA~\cite{esposito2026genia}, $K{=}0$ & 65.9 & $+5.1$ $[-0.0, +10.4]$ & 42.9 & $+8.0$ $[+3.9, +12.5]$ & 66.7 & 8.1 & 24 \\
Test-time alignment & GenIA, $K{=}100$ & 65.6 & $+4.7$ $[-0.4, +10.1]$ & 42.7 & $+7.9$ $[+3.6, +12.7]$ & 66.0 & 8.3 & 24 \\
Test-time alignment & GenIA, $K{=}200$ & 65.3 & $+4.5$ $[-0.2, +9.6]$ & 41.7 & $+6.9$ $[+3.2, +11.1]$ & 66.1 & 7.8 & 26 \\
Alignment + Best-of-$N$ & GenIA + depth fit & 64.6 & $+3.8$ $[-2.1, +9.6]$ & 42.4 & $+7.6$ $[+2.8, +12.7]$ & 67.3 & 9.2 & 24 \\
Alignment + Best-of-$N$ & GenIA + agreement & 67.4 & $+6.6$ $[+1.7, +11.5]$ & 44.0 & $+9.1$ $[+5.1, +13.7]$ & 67.4 & 7.5 & 22 \\
Noise search & noise search~\cite{ma2025inference,its3d2025}, depth fit & 66.5 & $+5.6$ $[+2.4, +9.1]$ & 39.7 & $+4.8$ $[+2.4, +7.2]$ & 64.2 & 6.0 & 10 \\
Input selection & VLM input + depth fit & 64.6 & $+3.7$ $[-1.4, +8.9]$ & 38.1 & $+3.2$ $[-1.5, +7.8]$ & 60.1 & 17.8 & 26 \\
VLM judge & pairwise~\cite{wu2024gpteval3d}, 17 candidates & 62.5 & $+1.7$ $[-1.9, +5.1]$ & 35.9 & $+1.0$ $[-1.8, +3.8]$ & 58.2 & 6.9 & 19 \\
\textbf{Structure edits} & \textbf{\textbf{Redraft} (ours)} & \textbf{73.0} & $+12.2$ $[+8.8, +15.7]$ & \textbf{45.4} & $+10.6$ $[+6.9, +14.3]$ & 72.0 & \textbf{4.9} & \textbf{6} \\
Structure edits & Redraft from GenIA & 72.8 & $+11.9$ $[+7.4, +16.7]$ & \textbf{45.4} & $+10.5$ $[+6.6, +15.0]$ & \textbf{72.6} & 5.3 & 18 \\
\noalign{\vskip 2pt}\hdashline[1.5pt/1.5pt]\noalign{\vskip 2pt}
\textit{Oracle} & \textit{best of output + 16 samples} & 72.6 & $+11.7$ $[+9.2, +14.6]$ & 44.1 & $+9.3$ $[+7.4, +11.2]$ & 67.8 & 5.3 & 0 \\
\textit{Oracle} & \textit{best of GenIA + 16 samples} & 74.6 & $+13.8$ $[+9.1, +18.7]$ & 50.2 & $+15.3$ $[+11.5, +19.6]$ & 72.1 & 6.0 & 15 \\
\midrule
\multicolumn{9}{@{}l}{\emph{Generator: Hunyuan3D-2~\cite{zhao2025hunyuan3d} (no structure stage)}} \\
-- & Generator output & 51.1 & -- & 26.9 & -- & 49.7 & 9.7 & -- \\
Best-of-$N$ & depth fit & 57.6 & $+6.6$ $[+4.0, +9.2]$ & 32.0 & $+5.1$ $[+2.3, +7.9]$ & 57.5 & 8.1 & 10 \\
Best-of-$N$ & agreement & 53.6 & $+2.5$ $[+0.6, +4.3]$ & 28.7 & $+1.8$ $[+0.5, +3.0]$ & 50.9 & 9.2 & 12 \\
\noalign{\vskip 2pt}\hdashline[1.5pt/1.5pt]\noalign{\vskip 2pt}
\textit{Oracle} & \textit{best of output + 16 samples} & 63.6 & $+12.5$ $[+9.9, +15.4]$ & 35.6 & $+8.7$ $[+6.1, +11.5]$ & 60.6 & 7.5 & 0 \\
\bottomrule
\end{tabular}%
}%
\ifdim\wd\APDgridbox>\linewidth
  \typeout{APD-GRID:tab:main:scaled:\the\wd\APDgridbox}%
  \resizebox{\linewidth}{!}{\usebox{\APDgridbox}}%
\else\usebox{\APDgridbox}\fi
\end{table*}

\begin{figure*}[t]
\centering
\includegraphics[width=\linewidth]{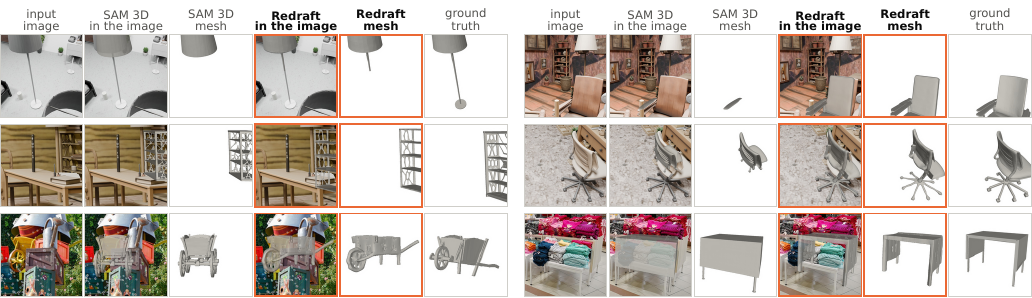}
\caption{\textbf{Object examples in the input camera} (selected): input image, SAM~3D's and Redraft's outputs over it and alone, ground truth. On SAGE (top), Redraft adds a pole under a lamp shade, turns a slab into an armchair, rebuilds a bookshelf and adds an office chair's missing base. On SA-3DAO photographs (bottom, Claude Fable 5.2), it turns a cart into a wheelbarrow and opens a solid block into a table.}
\label{fig:qual}
\end{figure*}

\subsection{Main results}
Redraft raises F5 from 60.8 to 73.0 (\cref{tab:main}).
This is 5.6 points $[+1.9, +9.7]$ above the strongest method without a VLM, GenIA + Best-of-16 by agreement, and 6.9 $[+3.6, +10.0]$ above Best-of-16 by depth fit.
At 2\,cm, its gain over GenIA + Best-of-16 is smaller and not significant.
Its gain in median Chamfer distance is not significant either, while its mean Chamfer distance is the lowest in \cref{tab:main}.
Redraft thus mainly corrects large, coarse errors in an object's placement, extent and parts (\cref{fig:qual}).
GenIA without refinement ($K = 0$) already grounds the pose in the estimated depth, and Redraft is 7.1 points above it, so alignment alone does not explain the gain.

\begin{figure*}[t]
\centering
\includegraphics[width=\textwidth]{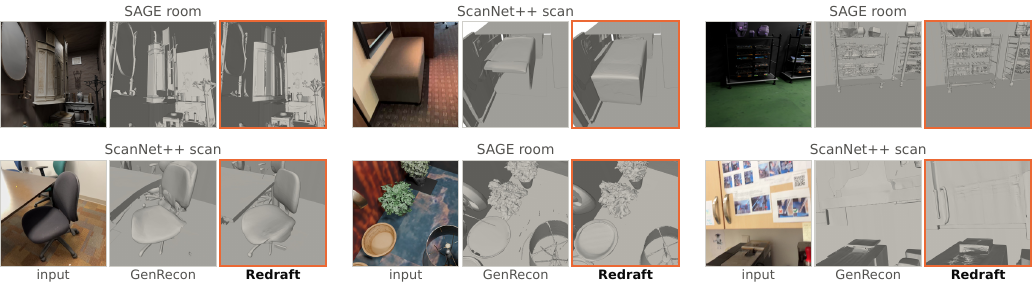}
\caption{\textbf{Rooms in the input camera} (selected), cropped to the edited chunk. On top, Redraft closes the cabinet left open, turns a tilted slab into the ottoman and rebuilds the shelves into straight posts and boards, yet whole-room F5 barely changes. Below, it rebuilds an office chair's broken back, closes a basket's rim and a wire bin's side, removing stray fragments, and adds two cabinet doors' handles.}
\label{fig:roomqual}
\end{figure*}

\paragraph{Real photographs.}
We run Redraft with Claude Fable 5.2, which matches gpt-6-astra on SAGE, on the 100 public SA-3DAO photographs~\cite{sam3d2025}.
It raises camera-frame F-score at 2.5\% of the object's longest side from 17.9 to 25.5 ($+7.6$ $[+4.4, +11.0]$), while a decode without edits gives 17.7 (supplementary Sec.~E).

\paragraph{Objects made worse.}
On SAM~3D, every method without a VLM makes 10 (noise search) to 26 of the 100 objects worse.
Redraft makes 6 worse, on par with noise search, and five of these six started at 88.7 F5 or higher.

\begin{figure}[t]
\centering
\includegraphics[width=\linewidth]{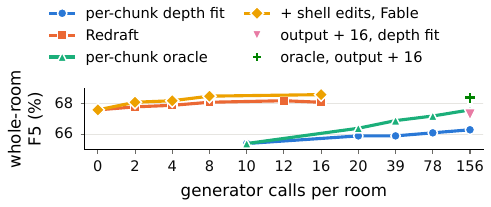}
\caption{\textbf{Room scaling curves} on the 30 test rooms. Each Redraft call decodes one chunk, and 0 calls is GenRecon's output (Fable: also edits the shells). Per-chunk Best-of-$N$ by depth fit and its oracle decode $N$ = 1 to 16 samples in each of the 9.8 chunks. Marks: pools that also hold GenRecon's output.}
\label{fig:roomcurve}
\end{figure}

\paragraph{Rooms.}
\Cref{tab:room} reports the 30 test rooms, scored on the whole room.
No method without a VLM significantly improves on GenRecon's output.
GenRecon's learned corrector lowers F5 by 2.2 points, and selection among the corrector's samples stays below the output with every score.
A ground-truth choice among these samples only ties the output.
Resampling each chunk's shell as well and picking by depth fit adds 0.8 points, which is not significant.
Redraft is the only method significantly above GenRecon's output.
It gains 0.5 points, on par with a ground-truth choice (\cref{fig:roomcurve}), and is higher in 24 of the 30 rooms and in 5 of the 6 real scans (\cref{fig:roomqual}).
Combined with depth-fit shells, Redraft's object edits reach +1.3 (\cref{tab:room}).
With Claude Fable 5.2 also editing the shells, visible-surface F5 rises by 2.2 points (supplementary Sec.~E).

\begin{table}[t]
\centering
\scriptsize
\setlength{\tabcolsep}{0.9pt}
\caption{Whole-room F-scores (\%) on the 30 test rooms, room means. Object rows pick among 16 corrector samples per object before decoding, and Chunk rows per chunk after decoding all; Output + 16 also holds GenRecon's output. Shell rows also resample each chunk's shell, 16 samples beside GenRecon's. Oracles below the dashed line pick by ground truth. $\Delta$: paired difference to GenRecon's output, 95\% room bootstrap interval. CD: whole-room Chamfer distance (cm). Worse: rooms below GenRecon's output in F5. SAGE, Scans: F5 on the 24 SAGE rooms and the 6 ScanNet++ scans. Calls: generator calls per room, one per decoded chunk. $^\S$Claude Fable 5.2 also edits the shells.}
\label{tab:room}
\ifdefined\APDgridbox\else\newsavebox{\APDgridbox}\fi
\sbox{\APDgridbox}{%
\begin{tabular}{@{}lclccc cc@{}}
\toprule
 & \multicolumn{5}{c}{} & \multicolumn{2}{c}{F5$\uparrow$} \\
\cmidrule(lr){7-8}
Method & F5$\uparrow$ & $\Delta$ F5$\uparrow$ & CD$\downarrow$ & Worse$\downarrow$ & Calls & SAGE & Scans \\
\midrule
GenRecon~\cite{genrecon2026} & 67.6 & -- & 18.44 & -- & -- & 78.0 & 26.2 \\
+ learned corrector & 65.4 & $-2.2$ $[-2.7, -1.7]$ & 18.85 & 28 & 9.8 & 75.6 & 24.7 \\
Object, agreement & 66.3 & $-1.3$ $[-1.7, -1.0]$ & 18.67 & 27 & 9.8 & 76.6 & 25.3 \\
Object, depth fit & 66.7 & $-0.9$ $[-1.4, -0.5]$ & 18.59 & 23 & 9.8 & 76.9 & 25.8 \\
Object, trained verifier & 66.3 & $-1.3$ $[-1.7, -1.0]$ & 18.70 & 26 & 9.8 & 76.5 & 25.5 \\
Chunk, depth fit & 66.3 & $-1.3$ $[-1.7, -0.9]$ & 18.68 & 28 & 156.3 & 76.5 & 25.4 \\
Output + 16, depth fit & 67.3 & $-0.3$ $[-0.6, -0.1]$ & 18.51 & 17 & 156.3 & 77.7 & 25.4 \\
Shell, depth fit & 68.4 & $+0.8$ $[-0.3, +1.9]$ & 18.44 & 9 & 156.3 & 78.9 & 26.4 \\
Shell+object, depth fit & 67.5 & $-0.1$ $[-1.2, +1.0]$ & 18.59 & 16 & 166.0 & 77.9 & 26.0 \\
\textbf{\textbf{Redraft}} & 68.1 & $+0.5$ $[+0.3, +0.8]$ & 18.36 & \textbf{5} & 16 & 78.4 & 27.1 \\
+ shell edits, Fable$^\S$ & 68.6 & $+1.0$ $[-0.4, +2.5]$ & \textbf{18.18} & 11 & 16 & 78.3 & \textbf{29.6} \\
+ shell, depth fit & \textbf{69.0} & $+1.3$ $[+0.2, +2.4]$ & 18.35 & 7 & 172.3 & \textbf{79.4} & 27.4 \\
\noalign{\vskip 2pt}\hdashline[1.5pt/1.5pt]\noalign{\vskip 2pt}
\textit{Oracle, 16 samples} & 67.6 & $-0.0$ $[-0.4, +0.3]$ & 18.49 & 14 & 156.3 & 77.8 & 26.7 \\
\textit{Oracle, output + 16} & 68.4 & $+0.8$ $[+0.6, +1.0]$ & 18.36 & 0 & 156.3 & 78.7 & 27.3 \\
\textit{Oracle, shell} & 72.0 & $+4.4$ $[+3.2, +5.7]$ & 17.88 & 0 & 156.3 & 82.2 & 31.2 \\
\bottomrule
\end{tabular}%
}%
\ifdim\wd\APDgridbox>\linewidth
  \typeout{APD-GRID:tab:room:scaled:\the\wd\APDgridbox}%
  \resizebox{\linewidth}{!}{\usebox{\APDgridbox}}%
\else\usebox{\APDgridbox}\fi
\end{table}

\subsection{Ablations}
\Cref{tab:roles} changes one part of Redraft at a time on a fixed 40-object subset (supplementary Sec.~A).
For variants that were also run on all 100 objects, the text adds those results.

\begin{table}[t]
\centering
\scriptsize
\setlength{\tabcolsep}{2pt}
\caption{Ablations of Redraft (SAM~3D, 16 iterations, gpt-6-astra) on a fixed subset of 40 SAGE objects (25 rooms; \checkmark\ kept, $\times$ removed). Edit: VLM edits instead of prior samples. Review: the VLM compares renders with the image instead of depth fit (the judge, over independent candidates). Sequential: each edit starts from the kept state instead of 16 one-edit runs. Decoder: decoded instead of meshed directly. Open VLM: Qwen3.8-27B, same instruction. Other closed VLM: Claude Fable 5.2. r: random edits of matched number, type and size ($^\ddagger$: whole-object moves and scalings). Redraft $-$ variant: paired difference (positive: variant worse), 95\% interval. $^\dagger$Significant on all 100 objects.}
\label{tab:roles}
\ifdefined\APDgridbox\else\newsavebox{\APDgridbox}\fi
\sbox{\APDgridbox}{%
\begin{tabular}{@{}lcccccl@{}}
\toprule
Variant & \rotatebox{90}{Edit} & \rotatebox{90}{Review} & \rotatebox{90}{Sequential} & \rotatebox{90}{Decoder} & F5$\uparrow$ & Redraft $-$ variant \\
\midrule
\multicolumn{7}{@{}l}{\emph{Proposal, score and loop}} \\
SAM~3D output &  &  &  &  & 61.5 & $+9.9$ $[+5.2, +14.7]$ \\
prior samples, depth fit & $\times$ & $\times$ & $\times$ & \checkmark & 64.1 & $+7.3$ $[+1.6, +12.9]$ \\
prior samples, VLM judge & $\times$ & \checkmark & $\times$ & \checkmark & 61.7 & $+9.7$ $[+4.1, +15.2]$ \\
edits, depth fit$^\dagger$ & \checkmark & $\times$ & \checkmark & \checkmark & 66.9 & $+4.5$ $[-0.3, +9.8]$ \\
one-shot edits, depth fit & \checkmark & $\times$ & $\times$ & \checkmark & 69.6 & $+1.8$ $[-2.9, +6.8]$ \\
one-shot edits, VLM judge & \checkmark & \checkmark & $\times$ & \checkmark & 68.0 & $+3.4$ $[+0.6, +6.5]$ \\
edits meshed directly & \checkmark & \checkmark & \checkmark & $\times$ & 64.2 & $+7.2$ $[+1.6, +13.4]$ \\
random edits, depth fit & r & $\times$ & $\times$ & \checkmark & 54.5 & $+16.8$ $[+10.9, +22.7]$ \\
random edits, sequential, depth fit & r & $\times$ & \checkmark & \checkmark & 51.4 & $+20.0$ $[+15.0, +24.8]$ \\
random whole-object moves$^\ddagger$ & r & $\times$ & $\times$ & \checkmark & 60.4 & $+11.0$ $[+6.2, +16.1]$ \\
\textbf{\textbf{Redraft}} & \textbf{\checkmark} & \textbf{\checkmark} & \textbf{\checkmark} & \textbf{\checkmark} & 71.4 & -- \\
\midrule
\multicolumn{7}{@{}l}{\emph{Start, budget and VLM}} \\
start from GenIA's output & \checkmark & \checkmark & \checkmark & \checkmark & 71.4 & $-0.0$ $[-5.8, +5.8]$ \\
first 8 iterations$^\dagger$ & \checkmark & \checkmark & \checkmark & \checkmark & 67.9 & $+3.5$ $[-0.7, +8.3]$ \\
open VLM & \checkmark & \checkmark & \checkmark & \checkmark & 54.1 & $+17.2$ $[+11.4, +23.3]$ \\
other closed VLM & \checkmark & \checkmark & \checkmark & \checkmark & 70.8 & $+0.6$ $[-4.6, +6.0]$ \\
\bottomrule
\end{tabular}%
}%
\ifdim\wd\APDgridbox>\linewidth
  \typeout{APD-GRID:tab:roles:scaled:\the\wd\APDgridbox}%
  \resizebox{\linewidth}{!}{\usebox{\APDgridbox}}%
\else\usebox{\APDgridbox}\fi
\end{table}

\paragraph{Proposal and review.}
The VLM judge applies Redraft's review to resampling.
With the same VLM, renders and criteria, it picks one of the 17 Best-of-16 candidates in 16 pairwise comparisons.
The judge scores 9.7 points below Redraft, and 10.5 points below on all 100 objects, where it is also 3.6 points below depth-fit selection.
Comparing all pairs does not help (supplementary Sec.~E).
In the variant ``edits, depth fit'', the VLM edits without seeing the decoded results.
Redraft leads this variant by 3.2 points on all 100 objects but not significantly on the 40, and on all 100 these edits still beat Best-of-16 by depth fit.

\paragraph{VLM or random edits.}
We match random edits to the VLM's in number, type and size, decode them and pick by depth fit.
They fall below the generator's output, by 7.0 points in parallel and 10.1 in sequence (\cref{tab:roles}).
Random moves and scalings of the whole object are on par with the generator's output.
Random edits reach no higher coverage than the resampling oracle, while the VLM's one-shot edits reach 9.7 points higher coverage than random ones.
So the better structures come from the VLM's choice of edits.

\paragraph{Parallel or sequential.}
The parallel counterpart of Redraft spends the 16 calls on independent one-shot edits.
Each edit is decoded once and never shown to the VLM.
Both reach the same coverage on 40 objects (78.3 against 78.9), so the order of the edits does not change coverage.
Picked by depth fit, parallel edits level off after a few calls, at 70.6 after four and 69.6 after 16, while Redraft keeps rising to 71.4.
At 16 calls the two are on par, and the parallel edits cost less in VLM calls.
Picked by the VLM judge, the parallel edits are 3.4 points below Redraft (\cref{tab:roles}).

\paragraph{The decoder.}
Meshing the edited structure directly instead of decoding it returns 64.2 on 40 objects.
This is 7.2 points below Redraft and on par with the generator's output, and it makes 6 of the 40 objects worse, against 2 for Redraft (\cref{tab:roles}; supplementary Sec.~E).
The decoder is what turns a coarse voxel edit into a surface the generator can produce.

\begin{table}[t]
\centering
\scriptsize
\setlength{\tabcolsep}{4pt}
\begin{tabular}{@{}llcccc@{}}
\toprule
& & \multicolumn{4}{c}{smallest error the VLM resolves (voxels)} \\
\cmidrule(l){3-6}
Generator & VLM & shift & thinning & extra box & missing box \\
\midrule
GenRecon & gpt-6-astra & 4 & 4 & 8 & 8 \\
 & Claude Fable 5.2 & 2 & 4 & 8 & 4 \\
 & Qwen3.8-27B & -- & -- & -- & -- \\
SAM~3D & gpt-6-astra & 2 & 1 & 1 & 1 \\
\bottomrule
\end{tabular}
\caption{\textbf{What the VLM resolves.} Smallest error of each type for which the VLM picks the ground truth over a copy with that error above chance (95\% interval; 30 objects on GenRecon, 40 on SAM~3D; --: none up to 16). A voxel is 13\,mm on GenRecon and 30\,mm on SAM~3D. Counts and F5 costs: supplementary Sec.~C.}
\label{tab:resolution}
\end{table}

\paragraph{What the VLM resolves.}
The judge is near chance between samples, but not for lack of resolution.
Given one error of known size, the VLM resolves a few voxels (\cref{tab:resolution}) and local errors best.
On SAM~3D it spots an extra or missing box of one voxel, but detects a whole-object shift only at two voxels, which lowers F5 by 19.6 points.
Samples differ in small, spread-out errors.
Redraft's edits instead change whole parts, placement and extent (\cref{fig:workflow}).

\paragraph{Start, input and VLM.}
Starting from GenIA's output changes nothing, nor does letting the VLM choose the input view, mask and crop without seeing the generator's output (\cref{tab:main}).
The VLM matters most.
The open Qwen3.8-27B resolves no controlled error (\cref{tab:resolution}), and with it Redraft scores 17.2 points lower than with gpt-6-astra and 7.4 below the generator's output.
The closed Claude Fable 5.2 is on par with gpt-6-astra (supplementary Sec.~E).

\section{Limitations}
\label{sec:limitations}
On the room test set, the gain is small, 0.5 points and on par with a ground-truth choice.
With Claude Fable 5.2 also editing the shells, it gains 1.0 point, not significant.
Room errors are likely finer than the VLM resolves.
GenRecon's voxels are 13\,mm, against 30\,mm in SAM~3D's edited grid.
The VLM needs errors of four to eight voxels on GenRecon but one or two on SAM~3D (\cref{tab:resolution}), and 76\% of GenRecon's sample error lies within four voxels (supplementary Sec.~C).
Repeated runs of Redraft agree on average but vary on single objects (supplementary Sec.~E).
On SA-3DAO, we align both meshes in pose and scale, as its shape protocol does.
Redraft is then on par with SAM~3D's output ($-3.2$ $[-6.8, +0.3]$) and with a decode of that output without edits ($-0.8$ $[-4.1, +2.6]$).
The edits are thus not the source of the shape loss, which comes from the larger structure grid.
The gain holds with the closed VLMs like gpt-6-astra and Claude Fable 5.2 but not with the open Qwen3.8-27B.
Parallel one-shot edits match Redraft at 16 iterations at a lower VLM cost, and neither was run beyond 16.
Redraft takes 284 GPU seconds per object against 172 for Best-of-16, and with Claude Fable 5.2 its VLM calls cost 2.48 dollars per object at list prices (supplementary Tab.~S3). It also needs an editable structure stage, unlike vector-set generators such as Hunyuan3D-2.

\section{Conclusion}
\label{sec:conclusion}
At matched generator calls, resampling saturates early on SAM~3D, whereas VLM edits of the generator's structure, decoded by its frozen second stage, keep improving the output.
On GenRecon rooms, Redraft is the only method that significantly improves the generator's output.
Training the structure stage, decoder or agent for revision may help further.

\FloatBarrier
\label{apd:main-end}
\section*{LLM Usage Statement}
LLMs are part of the method and the experiments, and we also used them in the research and the writing.
\emph{Method.}
Redraft's agent is the closed VLM gpt-6-astra. The same model serves as the VLM judge, chooses the input in VLM input selection and is tested in the controlled resolution study.
Claude Fable 5.2 and the open Qwen3.8-27B replace gpt-6-astra in the ablations and are also tested in the resolution study. Claude Fable 5.2 also edits the room shells in one room experiment (\cref{sec:redraft,sec:experiments}), and Qwen3.8-27B drives an adaptation of VLM3D's guidance (supplementary Sec.~E).
\emph{Code.}
An LLM coding agent (Claude Opus 5.5) wrote and ran most of the experiment, evaluation and plotting code under the authors' direction, following protocols fixed before scoring. It also proposed several of the ablations, and the authors chose among them. A separate agent run recomputed each experiment's results from the stored per-object records.
\emph{Writing.}
Claude Opus 5.5 drafted and revised the text, the tables and the figure code with an in-house tool that checks every number in the text against the measured results and every citation against its bibliographic record, and it assisted the related-work search. Simulated reviews by Claude Opus 5.5 were used to find unclear or unsupported passages.
The authors chose the research questions, the method, the framing and the experiments, and are responsible for all content.

\bibliographystyle{ieeenat_fullname}
\bibliography{main}

\appendix
\setcounter{figure}{0}\setcounter{table}{0}
\renewcommand{\theHfigure}{S\arabic{figure}}\renewcommand{\theHtable}{S\arabic{table}}
\renewcommand{\thefigure}{S\arabic{figure}}
\renewcommand{\thetable}{S\arabic{table}}
\twocolumn[{\centering{\Large\bfseries Redraft, Don't Resample: When Test-Time Compute Scales in Generative 3D Reconstruction\par}\vspace{0.4em}{\large Supplementary Material\par}\vspace{1.2em}}]
\renewcommand{\dbltopfraction}{0.9}
\label{apd:appendix-start}
\makeatletter
\setlength{\@fptop}{0pt}
\setlength{\@fpsep}{8pt plus 2pt}
\setlength{\@fpbot}{0pt plus 1fil}
\setlength{\@dblfptop}{0pt}
\setlength{\@dblfpsep}{8pt plus 2pt}
\setlength{\@dblfpbot}{0pt plus 1fil}
\makeatother
\renewcommand{\floatpagefraction}{0.92}
\renewcommand{\dblfloatpagefraction}{0.92}
\renewcommand{\textfraction}{0.12}
\renewcommand{\topfraction}{0.88}
\raggedbottom
\section{Overview and protocol details}%
\label{apd:appendix-sec-1}

\label{sec:app-01}
\newcommand{\SCbaselineFfive}{37.0}
\newcommand{\SCbaselineFtwo}{15.3}
\newcommand{\SCbaselineFten}{55.0}
\newcommand{\SCcontextFfive}{36.9}
\newcommand{\SCcontextFtwo}{15.4}
\newcommand{\SCcontextFten}{54.7}
\newcommand{\SCagreementFfive}{36.4}
\newcommand{\SCagreementFtwo}{15.4}
\newcommand{\SCagreementFten}{53.4}
\newcommand{\SCTtFfive}{36.0}
\newcommand{\SCTtFtwo}{15.0}
\newcommand{\SCTtFten}{53.0}
\newcommand{\GPURD}{284}
\newcommand{\GPUUPRD}{598}
\newcommand{\SETUPRD}{108}
\newcommand{\DECRD}{94}
\newcommand{\GPURDG}{417}
\newcommand{\GPUUPRDG}{701}
\newcommand{\SETUPRDG}{107}
\newcommand{\DECRDG}{95}
\newcommand{\BUDGETROWS}{1 & 61.9 & 64.4 & 60.9 & 71.0 & 0.8 & $-5.2$ $[-8.4, -2.1]$ & $-6.5$ $[-11.5, -1.6]$ \\
2 & 64.4 & 66.9 & 61.5 & 73.3 & 1.6 & $-4.6$ $[-7.9, -1.3]$ & $-5.9$ $[-10.9, -0.9]$ \\
3 & -- & -- & 62.8 & 74.1 & 2.5 & $-3.3$ $[-6.9, +0.1]$ & $-4.5$ $[-9.4, +0.2]$ \\
4 & 65.2 & 69.2 & 64.6 & 75.6 & 3.7 & $-1.5$ $[-5.5, +2.4]$ & $-2.8$ $[-8.2, +2.6]$ \\
5 & -- & -- & 66.5 & 77.0 & 5.1 & $+0.4$ $[-3.6, +4.3]$ & $-0.9$ $[-5.2, +3.8]$ \\
6 & -- & -- & 68.3 & 77.7 & 6.5 & $+2.1$ $[-2.3, +6.4]$ & $+0.9$ $[-4.2, +6.1]$ \\
7 & -- & -- & 69.1 & 78.0 & 8.1 & $+3.0$ $[-1.1, +6.8]$ & $+1.7$ $[-2.9, +6.6]$ \\
8 & 65.9 & 70.9 & 70.2 & 78.3 & 10.1 & $+4.1$ $[+0.6, +7.6]$ & $+2.8$ $[-2.0, +7.7]$ \\
9 & -- & -- & 70.4 & 78.5 & 12.0 & $+4.2$ $[+0.5, +7.9]$ & $+3.0$ $[-1.8, +7.9]$ \\
10 & -- & -- & 71.2 & 78.7 & 14.2 & $+5.1$ $[+1.7, +8.4]$ & $+3.8$ $[-0.6, +8.5]$ \\
11 & -- & -- & 71.6 & 78.8 & 16.5 & $+5.4$ $[+1.9, +8.8]$ & $+4.2$ $[-0.1, +8.8]$ \\
12 & -- & -- & 71.3 & 79.3 & 18.8 & $+5.2$ $[+1.6, +8.7]$ & $+3.9$ $[-0.4, +8.6]$ \\
13 & -- & -- & 71.6 & 79.5 & 21.4 & $+5.5$ $[+2.2, +8.7]$ & $+4.3$ $[+0.3, +8.6]$ \\
14 & -- & -- & 71.6 & 79.5 & 23.8 & $+5.5$ $[+2.4, +8.6]$ & $+4.2$ $[+0.3, +8.6]$ \\
15 & -- & -- & 72.6 & 79.6 & 26.4 & $+6.5$ $[+3.3, +9.6]$ & $+5.2$ $[+1.5, +9.1]$ \\
16 & 66.1 & 72.6 & 73.0 & 79.6 & 33.0 & $+6.9$ $[+3.6, +10.0]$ & $+5.6$ $[+1.9, +9.7]$ \\}
\newcommand{\USDjudge}{1.24}
\newcommand{\SECinsel}{290}
\newcommand{\USDinsel}{0.22}
\newcommand{\GPUMroomsingle}{5.0}
\newcommand{\GPUMroomctx}{7.7}
\newcommand{\GPUMroomobj}{21.2}
\newcommand{\GPUMroomchunk}{31.8}
\newcommand{\GPUMroomrd}{7.2}
\newcommand{\RGObjOut}{63.7}
\newcommand{\RGObjRd}{65.7}
\newcommand{\RGObjBon}{59.9}
\newcommand{\RGObjRdsh}{65.6}
\newcommand{\RGVisOut}{70.3}
\newcommand{\RGVisRd}{71.0}
\newcommand{\RGVisBon}{69.7}
\newcommand{\RGVisRdsh}{71.6}
\newcommand{\RGShellOut}{69.7}
\newcommand{\RGShellRd}{69.7}
\newcommand{\RGShellBon}{69.6}
\newcommand{\RGShellRdsh}{71.1}
\newcommand{\RGdObjRd}{$+2.0$ $[+1.1, +3.0]$}
\newcommand{\RGdVisRd}{$+0.7$ $[+0.4, +1.1]$}
\newcommand{\RGdShellRd}{$+0.0$ $[-0.0, +0.1]$}
\newcommand{\RGdObjBon}{$-3.8$ $[-5.2, -2.4]$}
\newcommand{\RGdVisBon}{$-0.6$ $[-1.0, -0.2]$}
\newcommand{\RGdShellBon}{$-0.1$ $[-0.4, +0.1]$}
\newcommand{\RGdObjRdsh}{$+1.9$ $[+0.9, +3.0]$}
\newcommand{\RGdVisRdsh}{$+1.4$ $[+0.0, +2.5]$}
\newcommand{\RGdShellRdsh}{$+1.4$ $[-0.1, +2.8]$}
\newcommand{\RGObjBetter}{25}
\newcommand{\RJusd}{8.3}
\newcommand{\USDroom}{39.9}
\newcommand{\ROOMIDSsage}{\texttt{004c0c9d}, \texttt{06f5baa0}, \texttt{12998631}, \texttt{16996aa1}, \texttt{298a5bae}, \texttt{3b285380}, \texttt{4078bb0b}, \texttt{45f03075}, \texttt{4a8558fe}, \texttt{4ce0c9bc}, \texttt{4d79b58f}, \texttt{64d6479a}, \texttt{6866cfc9}, \texttt{697e9b45}, \texttt{6bd947e6}, \texttt{77ea2e12}, \texttt{8b491ce3}, \texttt{9cce74c5}, \texttt{a8c806d7}, \texttt{b66c6e03}, \texttt{d0f45771}, \texttt{dd78bf28}, \texttt{e8e2b7ef}, \texttt{f3b03a03}}
\newcommand{\ROOMIDSscan}{\texttt{3864514494}, \texttt{3db0a1c8f3}, \texttt{5748ce6f01}, \texttt{6115eddb86}, \texttt{ac48a9b736}, \texttt{d755b3d9d8}}
\newcommand{\OBJROWS}{\texttt{0a24404d} & reflector, lamp, sofa, plant \\
\texttt{c47d4203} & bookshelf, studentdesk, cushion, whiteboard \\
\texttt{c7a597b1} & plant, floorlamp, artwork, lighting \\
\texttt{c6163283} & shelf, armchair, lampsofa, plantfloor \\
\texttt{e4e86438} & table, showcase, stool, brasslantern \\
\texttt{637494da} & statue, sconce, plant, chair \\
\texttt{421915b0} & table, chair, plantfloor, extinguisher \\
\texttt{67b5089c} & shelf, lamp, caddy, basket \\
\texttt{f214f939} & bookshelf, chair, lamp, wiring \\
\texttt{1e8c2e9e} & table, bench, plant, lamp \\
\texttt{31d57293} & bench, plant, floorlamp, cabinet \\
\texttt{1b967f3d} & neonsign, cabinet, walllight, wallclock \\
\texttt{6e7cff3b} & cushion, lantern, plant, lantern \\
\texttt{38482245} & bench, flag, shelf, chair \\
\texttt{2d977f10} & toilet, basket, shelf, wastebin \\
\texttt{ccbcb739} & floorlamp, bench, coffeetable, wallmirror \\
\texttt{c54fbdec} & shelf, showcase, plant floor, chair \\
\texttt{d7059e42} & floorlamp, readinglampafc, mirror, ficus \\
\texttt{1ec36adb} & cabinet, sink, worksurface, island \\
\texttt{fc85ba16} & floorlamp, chair, clock, shelf \\
\texttt{b3e24fcd} & bench, shelf, plant, sidetable \\
\texttt{843a582c} & chair, basket, table, dispenser \\
\texttt{378f1081} & gradientwall, lamp, poster, cabinet \\
\texttt{a4241ed6} & floorlamp, styliststool, mirror, floorlamp \\
\texttt{11aa95cb} & workbench, plant, chair, fireextinguisher \\}
\newcommand{\FBusd}{2.48}
\newcommand{\ABLPOSTROWS}{SAM~3D output & 61.5 & $+9.9$ $[+5.2, +14.7]$ & 58.3 & $+11.5$ $[+5.2, +18.5]$ \\
prior samples, depth fit & 64.1 & $+7.3$ $[+1.6, +12.9]$ & 59.5 & $+10.3$ $[+2.7, +18.1]$ \\
prior samples, VLM judge & 61.7 & $+9.7$ $[+4.1, +15.2]$ & 59.0 & $+10.8$ $[+2.7, +19.1]$ \\
edits, depth fit & 66.9 & $+4.5$ $[-0.3, +9.8]$ & 64.4 & $+5.5$ $[-1.1, +13.3]$ \\
one-shot edits, depth fit & 69.6 & $+1.8$ $[-2.9, +6.8]$ & 66.7 & $+3.1$ $[-2.9, +10.5]$ \\
one-shot edits, VLM judge & 68.0 & $+3.4$ $[+0.6, +6.5]$ & 65.5 & $+4.3$ $[+1.1, +7.7]$ \\
edits meshed directly & 64.2 & $+7.2$ $[+1.6, +13.4]$ & 61.3 & $+8.5$ $[+1.4, +17.1]$ \\
random edits, depth fit & 54.5 & $+16.8$ $[+10.9, +22.7]$ & 50.0 & $+19.8$ $[+11.7, +28.0]$ \\
random edits, sequential, depth fit & 51.4 & $+20.0$ $[+15.0, +24.8]$ & 49.9 & $+19.9$ $[+13.2, +27.1]$ \\
random whole-object moves & 60.4 & $+11.0$ $[+6.2, +16.1]$ & 56.8 & $+13.0$ $[+6.0, +20.3]$ \\
\textbf{Redraft} & 71.4 & -- & 69.8 & -- \\
\midrule
start from GenIA's output & 71.4 & $-0.0$ $[-5.8, +5.8]$ & 66.4 & $+3.4$ $[-2.3, +9.5]$ \\
first 8 iterations & 67.9 & $+3.5$ $[-0.7, +8.3]$ & 65.2 & $+4.6$ $[-0.6, +10.5]$ \\
open VLM & 54.1 & $+17.2$ $[+11.4, +23.3]$ & 52.2 & $+17.6$ $[+11.0, +24.3]$ \\
other closed VLM & 70.8 & $+0.6$ $[-4.6, +6.0]$ & 67.5 & $+2.3$ $[-4.2, +9.8]$ \\}
\newcommand{\ABLPOSTROOMS}{24}
\newcommand{\ABLPOSTRD}{69.8}
\newcommand{\MOREBASEROWS}{Redraft, gpt-6-astra & 71.4 & -- & 69.8 & -- \\
Redraft, Claude Fable 5.2 & 70.8 & -- & 67.5 & -- \\
\midrule
\multicolumn{5}{@{}l}{\emph{Without a VLM (Redraft with gpt-6-astra minus variant)}} \\
depth-residual edits & 63.9 & $+7.4$ $[+1.9, +13.2]$ & 60.3 & $+9.5$ $[+2.2, +17.3]$ \\
\midrule
\multicolumn{5}{@{}l}{\emph{Claude Fable 5.2 (Redraft with Claude Fable 5.2 minus variant)}} \\
VLM knockout over 17 samples & 62.4 & $+8.3$ $[+4.2, +13.1]$ & 59.6 & $+8.0$ $[+3.2, +13.5]$ \\
knockout over depth fit's top 4 & 64.6 & $+6.1$ $[+2.3, +10.6]$ & 60.5 & $+7.0$ $[+2.1, +12.5]$ \\
VLM score of each sample & 63.7 & $+7.0$ $[+2.4, +12.2]$ & 60.9 & $+6.6$ $[+1.1, +12.9]$ \\
knockout with three votes & 62.5 & $+8.3$ $[+4.2, +13.0]$ & 59.5 & $+8.0$ $[+3.2, +13.5]$ \\
agent editing the output & 55.2 & $+15.6$ $[+9.6, +22.0]$ & 52.3 & $+15.2$ $[+9.3, +21.6]$ \\
agent from depth points & 59.5 & $+11.3$ $[+5.8, +16.7]$ & 57.6 & $+10.0$ $[+4.1, +16.0]$ \\
\midrule
\multicolumn{5}{@{}l}{\emph{Open VLM (Redraft with gpt-6-astra minus variant)}} \\
Redraft with Step-3.7-Flash & 45.0 & $+26.4$ $[+17.8, +35.3]$ & 41.3 & $+28.5$ $[+18.5, +39.3]$ \\}
\newcommand{\VLMROWS}{gpt-6-astra & 68.5 & $+9.9$ $[+5.2, +14.7]$ \\
Claude Fable 5.2 & 75.1 & $+9.3$ $[+4.2, +14.1]$ \\
Step-3.7-Flash & 53.1 & $-16.5$ $[-23.3, -10.1]$ \\
Qwen3.8-27B & 51.4 & $-7.4$ $[-12.5, -2.5]$ \\}
\newcommand{\BUDGETTTROWS}{1 & 65.2 & 69.3 & $-4.1$ $[-7.3, -1.4]$ \\
2 & 67.2 & 68.5 & $-1.3$ $[-4.3, +1.5]$ \\
4 & 64.9 & 67.1 & $-2.3$ $[-5.6, +0.8]$ \\
8 & 67.8 & 67.2 & $+0.6$ $[-3.1, +3.9]$ \\
16 & 68.2 & 66.4 & $+1.8$ $[-0.6, +4.2]$ \\
24 & 71.3 & 66.7 & $+4.5$ $[-0.0, +9.5]$ \\
32 & 71.6 & 67.3 & $+4.3$ $[-0.8, +9.9]$ \\}
\newcommand{\TRELLISROWS}{output & 25.4 & 61.5 \\
Best-of-16, depth fit & 41.5 & 64.1 \\
Best-of-16, agreement & 35.5 & 61.1 \\
oracle over 17 (ground truth) & 55.8 & 72.3 \\
\textbf{Redraft}, Claude Fable 5.2 & 65.2 & 70.8 \\}
\newcommand{\SABASEROWS}{SAM~3D output & 17.9 & $+7.6$ $[+4.4, +11.0]$ & 58.2 & 61.3 & 20.7 \\
decode without edits & 17.7 & $+7.8$ $[+4.7, +11.1]$ & 56.3 & 58.7 & 17.0 \\
Best-of-16, depth fit & 22.0 & $+3.5$ $[+1.1, +6.2]$ & 55.9 & 59.1 & 21.0 \\
Best-of-16, agreement & 20.7 & $+4.8$ $[+1.7, +8.2]$ & 58.4 & 61.4 & 21.7 \\
Best-of-16, verifier & 19.2 & $+6.3$ $[+3.2, +9.7]$ & 58.0 & 62.0 & 20.8 \\
noise search, depth fit & 22.5 & $+3.0$ $[+0.5, +5.7]$ & 56.9 & 61.4 & 20.7 \\
GenIA ($K = 0$) & 22.6 & $+2.9$ $[-0.1, +6.3]$ & 46.7 & 62.5 & 20.2 \\
GenIA ($K = 100$) & 21.1 & $+4.4$ $[+1.4, +7.9]$ & 45.5 & 62.7 & 20.3 \\
GenIA + Best-of-16, depth fit & 21.5 & $+4.0$ $[+0.6, +7.5]$ & 42.4 & 62.2 & 21.0 \\
GenIA + Best-of-16, agreement & 22.4 & $+3.1$ $[+0.2, +6.5]$ & 46.2 & 61.9 & 20.8 \\
GenIA + Best-of-16, verifier & 20.9 & $+4.6$ $[+1.3, +8.2]$ & 45.4 & 62.4 & 21.2 \\
\midrule
\textbf{Redraft}, Claude Fable 5.2 & 25.5 & -- & 57.5 & 58.0 & 16.6 \\
\midrule
oracle over 17 (ground truth) & 31.1 & $-5.6$ $[-8.9, -2.2]$ & 69.8 & 75.2 & 32.3 \\}
\newcommand{\SECgbonfail}{4590}
\newcommand{\SECsingle}{82}
\newcommand{\SECbonobs}{172}
\newcommand{\SECgeniakz}{165}
\newcommand{\SECgeniakozz}{215}
\newcommand{\SECgeniaktzz}{268}
\newcommand{\SECgbontt}{4577}
\newcommand{\SEChsingle}{65}
\newcommand{\SEChbonobs}{701}
\newcommand{\GKzero}{65.9}
\newcommand{\GKtwentyfive}{65.6}
\newcommand{\GKfifty}{65.7}
\newcommand{\GKhundred}{65.6}
\newcommand{\GKtwohundred}{65.3}
\newcommand{\RDusd}{33.0}
\newcommand{\RDwall}{38.2}
\newcommand{\RDresp}{87}
\newcommand{\RDkept}{21}
\newcommand{\RDGusd}{31.2}
\newcommand{\RDGwall}{34.8}
\newcommand{\RDGresp}{86}
\newcommand{\RDGkept}{29}
\newcommand{\SAcO}{17.9}
\newcommand{\SAcR}{25.5}
\newcommand{\SAcN}{17.7}
\newcommand{\SArO}{58.2}
\newcommand{\SArR}{57.5}
\newcommand{\SArN}{56.3}
\newcommand{\SAvO}{61.2}
\newcommand{\SAvR}{58.0}
\newcommand{\SAvN}{58.8}
\newcommand{\SAvoO}{20.6}
\newcommand{\SAvoR}{16.7}
\newcommand{\SAvoN}{16.8}
\newcommand{\SAdc}{$+7.6$ $[+4.4, +11.0]$}
\newcommand{\SAdcn}{$+7.8$ $[+4.7, +11.1]$}
\newcommand{\SAdno}{$-0.2$ $[-0.7, +0.4]$}
\newcommand{\SAdfa}{$-1.6$ $[-5.1, +1.4]$}
\newcommand{\SAdr}{$-0.7$ $[-4.2, +2.9]$}
\newcommand{\SAdv}{$-3.2$ $[-6.8, +0.3]$}
\newcommand{\SAdvn}{$-0.8$ $[-4.1, +2.6]$}
\newcommand{\SAdvno}{$-2.4$ $[-3.6, -1.2]$}
\newcommand{\SAdvo}{$-3.9$ $[-5.9, -2.0]$}
\newcommand{\SAdvon}{$-0.1$ $[-1.8, +1.6]$}
\newcommand{\OSdepth}{71.3}
\newcommand{\OSjudge}{69.9}
\newcommand{\OSdD}{$+1.7$ $[-0.6, +4.3]$}
\newcommand{\OSdJ}{$+3.1$ $[+0.9, +5.4]$}
\newcommand{\OSdDp}{$+2.2$ $[-0.6, +5.2]$}
\newcommand{\OSdJp}{$+3.4$ $[+0.9, +5.9]$}
\newcommand{\OSdC}{$+0.1$ $[-1.0, +1.3]$}
\newcommand{\OSbJ}{55}
\newcommand{\OSwJ}{31}
\newcommand{\OSusd}{20.2}
\newcommand{\OSjusd}{1.2}
\newcommand{\ONESHOTROWS}{1 & 60.9 & 69.3 & 71.0 & 72.8 \\
2 & 61.5 & 70.8 & 73.3 & 74.8 \\
4 & 64.6 & 71.2 & 75.6 & 76.3 \\
8 & 70.2 & 71.5 & 78.3 & 77.7 \\
12 & 71.3 & 71.3 & 79.3 & 79.1 \\
16 & 73.0 & 71.3 & 79.6 & 79.6 \\}
\newcommand{\NGf}{62.3}
\newcommand{\NGdS}{$+4.0$ $[-2.7, +10.9]$}
\newcommand{\NGdB}{$+2.8$ $[-4.2, +10.1]$}
\newcommand{\NGdE}{$-7.5$ $[-15.9, +0.1]$}
\newcommand{\NGdO}{$-7.5$ $[-14.5, -0.4]$}
\newcommand{\NGdF}{$+1.8$ $[-5.5, +9.4]$}
\newcommand{\NGout}{27}
\newcommand{\NGfrac}{21}
\newcommand{\NGusd}{33.0}
\newcommand{\ALIGNROWS}{SAM~3D output & 60.8 & 85.7 & 64.6 & 22.9 \\
Best-of-16, depth fit & 66.1 & 85.6 & 63.2 & 23.9 \\
GenIA + Best-of-16, depth fit & 64.6 & 73.9 & 67.0 & 25.3 \\
GenIA + Best-of-16, agreement & 67.4 & 78.3 & 66.8 & 24.2 \\
\textbf{Redraft} & 73.0 & 87.6 & 67.0 & 24.4 \\}
\newcommand{\ALdSc}{$+12.2$ $[+8.7, +15.7]$}
\newcommand{\ALdSr}{$+1.8$ $[+0.1, +3.8]$}
\newcommand{\ALdSv}{$+2.3$ $[-0.4, +5.3]$}
\newcommand{\ALdSvo}{$+1.6$ $[-0.8, +4.0]$}
\newcommand{\ALdGr}{$+13.7$ $[+6.8, +21.0]$}
\newcommand{\ALdGv}{$-0.1$ $[-3.2, +3.3]$}
\newcommand{\ALnc}{$0.0$ $[-1.2, +1.7]$}
\newcommand{\ALrnc}{$+8.6$ $[+3.4, +14.4]$}
\newcommand{\ALnv}{$-2.1$ $[-3.4, -0.7]$}
\newcommand{\ALnctrl}{20}
\newcommand{\TFcostshiftOne}{3.6}
\newcommand{\TFcostshiftTwo}{19.6}
\newcommand{\TFcostshiftFour}{39.0}
\newcommand{\TFcostshiftEight}{63.5}
\newcommand{\TFcostshiftOneSix}{87.3}
\newcommand{\TFcostthinOne}{3.5}
\newcommand{\TFcostthinTwo}{11.6}
\newcommand{\TFcostthinFour}{28.8}
\newcommand{\TFcostthinEight}{50.6}
\newcommand{\TFcostthinOneSix}{77.1}
\newcommand{\TFcostextraOne}{0.0}
\newcommand{\TFcostextraTwo}{0.0}
\newcommand{\TFcostextraFour}{0.9}
\newcommand{\TFcostextraEight}{8.8}
\newcommand{\TFcostextraOneSix}{32.3}
\newcommand{\TFcostmissingOne}{0.0}
\newcommand{\TFcostmissingTwo}{0.0}
\newcommand{\TFcostmissingFour}{0.2}
\newcommand{\TFcostmissingEight}{1.9}
\newcommand{\TFcostmissingOneSix}{13.9}
\newcommand{\TFpoolgenreconastra}{68.5}
\newcommand{\TFpoolgenreconfableFiveTwo}{75.1}
\newcommand{\TFpoolgenreconqwen}{51.4}
\newcommand{\TFpoolgenreconfableFiveOnesupp}{66.7}
\newcommand{\TFpoolsamThreedastra}{86.8}
\newcommand{\TFsimsixf}{62.4}
\newcommand{\TFesixf}{62.5}

\label{app:protocol}

\begin{figure*}[t]
\centering
\includegraphics[width=\linewidth]{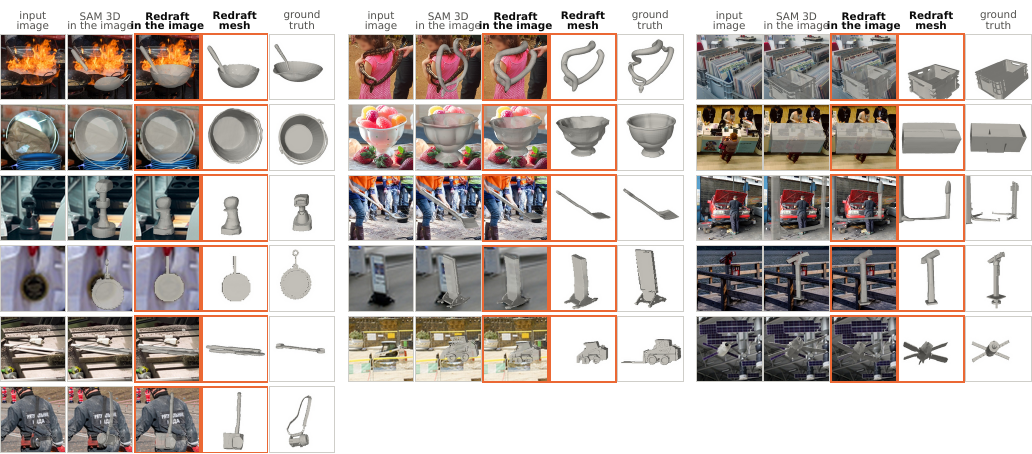}
\caption{\textbf{SA-3DAO photographs} (selected; Redraft with Claude Fable 5.2): input image, SAM~3D's output over it, Redraft's output over it and alone, and the ground truth placed by the dataset pose.}
\label{fig:exsa}
\end{figure*}

\begin{figure*}[t]
\centering
\includegraphics[width=\linewidth]{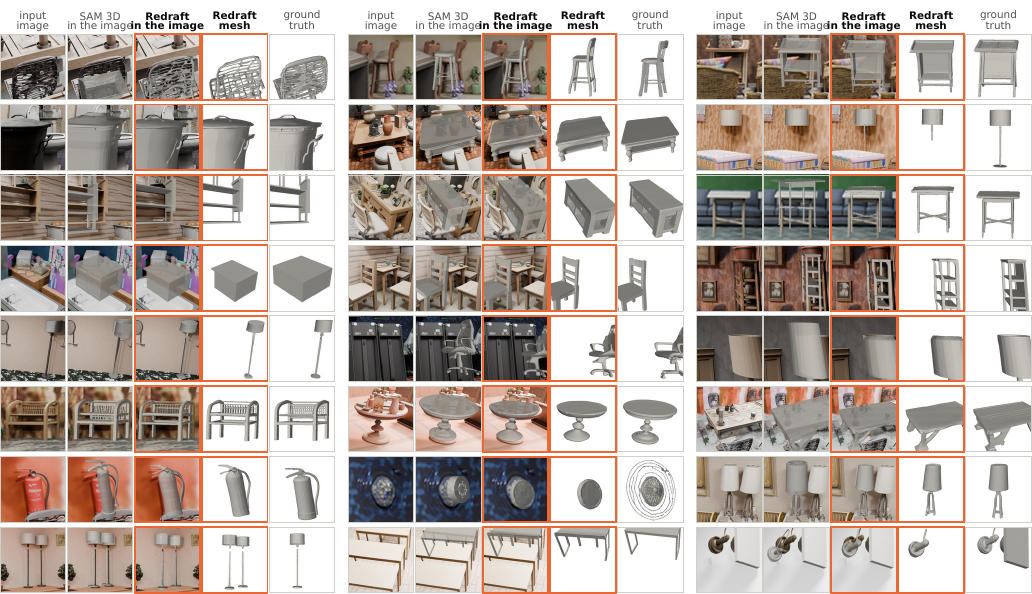}
\caption{\textbf{SAGE objects} (selected; Redraft with gpt-6-astra): input image, SAM~3D's output over it, Redraft's output over it and alone, and the ground truth.}
\label{fig:exsage}
\end{figure*}

\begin{figure*}[t]
\centering
\includegraphics[width=\linewidth]{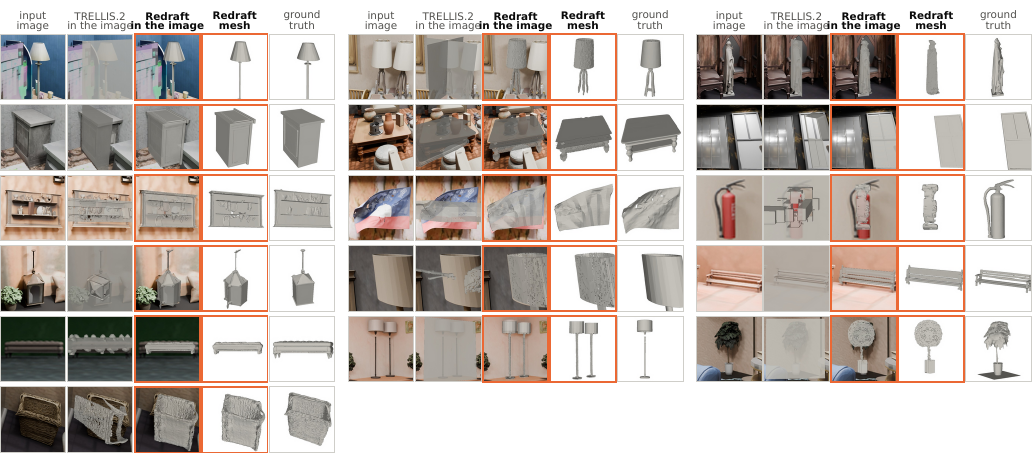}
\caption{\textbf{TRELLIS.2 as the generator} (selected; Redraft with Claude Fable 5.2): input image, TRELLIS.2's output over it, Redraft's output over it and alone, and the ground truth, cropped around Redraft's output and the ground truth.}
\label{fig:extrellis}
\end{figure*}

\paragraph{Overview.}
The table groups experiments by question. Rows marked \dag\ were run after the main paper was written and leave its numbers unchanged. Each \dag\ run with Claude Fable 5.2 uses Redraft-Fable (\cref{app:redraft}), as did the main paper's ``other closed VLM'' row in Tab.~4, SA-3DAO result and per-object API cost (\cref{tab:cost}). The \dag\ runs differ from it as follows.
New 32-call Redraft-Fable sessions double the iteration, turn, tool-call, output-token and time limits (\cref{tab:budget32}). Edits to a second generator, TRELLIS.2, retain its original grid size. Five pilot objects were scored before its placement code changed (\cref{tab:trellis}). The real-photograph and further baselines compare unchanged Redraft-Fable with additional methods (\cref{tab:sa3daobase}, \cref{tab:morebase}), including VIGA, absent from the main paper's comparisons.
\Cref{fig:exsa}, \cref{fig:exsage} and \cref{fig:extrellis} show example outputs, described in \cref{app:examples}.

\begin{center}
\scriptsize
\begin{tabular}{@{}ll@{}}
\toprule
Question & Where \\
\midrule
Were the settings tuned on the test objects? & \cref{app:protocol}, \cref{tab:ablpost} \\
What can the VLM judge, and what can a score select? & \cref{app:formal}, \cref{tab:acuityfull} \\
What does a run cost in GPU time and API dollars? & \cref{tab:cost}, \cref{fig:costcurve} \\
Does Redraft keep rising beyond 16 calls?\dag & \cref{tab:budget32} \\
Do one-shot edits match Redraft on all 100 objects?\dag & \cref{tab:oneshot100} \\
Does Redraft gain in the generator's own grid?\dag & \cref{app:added} \\
Do methods without a VLM win on real photographs?\dag & \cref{tab:sa3daobase} \\
How much of the gain survives alignment?\dag & \cref{tab:sagealigned} \\
Does Redraft work with a second generator?\dag & \cref{tab:trellis}, \cref{fig:extrellis} \\
How do whole rooms change? & \cref{app:rooms}, \cref{fig:roompanel} \\
Do edits chosen without a VLM help? & \cref{tab:ablpost}, \cref{tab:morebase} \\
Does the same VLM used to select match it?\dag & \cref{tab:morebase} \\
How does an existing VLM agent do?\dag & \cref{tab:morebase} \\
Which VLMs gain, and why do open ones fail?\dag & \cref{tab:vlms} \\
What do the outputs look like?\dag & \cref{fig:exsa}, \cref{fig:exsage}, \cref{fig:extrellis} \\
\bottomrule
\end{tabular}
\end{center}

\paragraph{Objects.}
Before running any method, we drew four objects per room from 25 SAGE rooms. A fixed rule replaced 19 of the 100 before scoring because no predicted instance overlapped their ground truth. After balancing room use, we ordered candidates within category groups by SHA-256 of \texttt{balanced-vlm-20261108-v1|} followed by the SAGE source identifier. \Cref{tab:panel} lists the 25 room identifiers and their four object categories per room.

\paragraph{Batches and development objects.}
Redraft's instructions, tools, model and limits were set on the first ten objects and frozen for the remaining ninety. A hash of panel object metadata selected five batches without images, quality scores or ground truth. Each batch's online outputs were sealed before reading its ground truth. The ten development objects span ten rooms whose other 30 objects are among the ninety. The other 15 rooms contain no development objects.
On the 90 objects run after the freeze, Redraft reaches 72.7, 7.1 points $[+3.0, +11.5]$ above GenIA + Best-of-16 by agreement.
On the 60 objects of the 15 rooms without a development object, it reaches 70.2, 7.6 points $[+2.5, +13.2]$ above that method.
The ablations of the main paper's Tab.~4 use the 40 objects of the first three batches (10, 10 and 20 objects, from all 25 rooms), so they include the ten development objects.

\begin{table}[t]
\centering
\small
\begin{tabular}{@{}ll@{}}
\toprule
Room & Objects \\
\midrule
\OBJROWS
\bottomrule
\end{tabular}
\caption{The object panel: 25 SAGE rooms in hash order and the categories of their four objects.}
\label{tab:panel}
\end{table}

\paragraph{Rooms.}
The 30 test rooms were drawn before any room-level run, in ascending SHA-256 order of \texttt{redraft-gaps-room-selection-20261113} and the room identifier.
They are 24 SAGE rooms from GenRecon's test split and six ScanNet++ validation scans.
The SAGE rooms exclude the rooms of the object test set and every room used in earlier experiments, and no earlier experiment used the scans.
The code release lists every room by its identifier (\texttt{results/rooms\_30/}).
Two of the 30 rooms also served as pilots of the shell-edit run (\cref{app:rooms}).

\paragraph{Scores.}
F-scores use 200{,}000 area-weighted samples per surface (1{,}000{,}000 for SA-3DAO) and no registration to ground truth.
The visible surface is the part of the ground-truth object reached by rays from the reference camera through the scene, with a tolerance of 2\,mm.
An invalid output scores zero and stays in the denominator.

\paragraph{Intervals.}
Paired intervals resample the 25 rooms with replacement 10{,}000 times, averaging all objects in the drawn rooms even for unequal subset counts per room. SA-3DAO intervals resample objects because none share rooms. \cref{tab:acuityfull} gives Wilson intervals. Intervals are descriptive, without multiple-comparison adjustment.

\section{Redraft details}%
\label{apd:appendix-sec-2}

\label{sec:app-02}
\label{app:redraft}

\paragraph{Tools.}
The VLM acts through tools and never sees ground truth.
An information tool reports the structure's frame, its number of occupied cells and the remaining budget.
Projection tools map structure cells to image pixels and back-project pixels with the estimated depth, and they return null where no depth is valid.
Edit tools delete the cells in a box, move or scale them, or add the surface (not the volume) of a box, ellipsoid, cylinder, cone or a tube swept along a polyline with a radius per point.
One transaction applies up to 32 edits and rolls back if any step fails.
The generate tool decodes the staged structure with the frozen second stage and overlays its mesh on the reference-camera input. Inspection tools enlarge reference-view regions or render free views without the input image for shape checks only. Decision tools accept, reject or continue a draft, or check out an earlier iteration without decoding. Iteration 0 is the input. Acceptance requires the candidate's feedback image from a prior turn.

\paragraph{Instruction.}
Every run receives the same instruction, which names no object class, no missing part and no repair:
\emph{``Improve the reconstructed structure to agree with the supplied observations within the execution budget. Preserve geometry supported by evidence. Use incremental coarse-to-fine refinement: establish coarse supported geometry, inspect the actual decoded result, then revise its placement, extent, shape and continuity using observation evidence.''}
The rest of the instruction explains the draft, checkout and stall-recovery tools in the same generic terms.

\paragraph{Limits.}
A run ends after 16 decoded iterations followed by at most eight review turns.
It also ends at 192 turns, 320 tool calls, 60{,}000 output tokens, 512 tool images or 90 minutes, and no new call is made once the API cost, priced as in \cref{tab:cost}, exceeds 50 dollars.
The model is gpt-6-astra at high reasoning effort.
The structure grid keeps its $64^3$ resolution over a domain enlarged twice around the input, so an edit can extend the object beyond its first bounding box.
Decoding uses the frozen sampler with Gaussian noise fixed per cell index, object and iteration, shared by both starts.
A failed decoding costs one iteration. After infrastructure failures, runs resumed once within their remaining budgets. All their turns, calls and costs were counted.

\paragraph{Redraft-Fable.}
Redraft-Fable, Redraft run by Claude Fable 5.2, uses a prompt adapted to that VLM on the 20 repeated-run objects (\cref{app:ablations}, ``Second VLM''). Five of these 20 are among the 30 post-freeze objects in the main paper's Tab.~4 outside the first ten. The prompt removes two early exits, explains scoring and requests all 16 iterations. The VLM runs at medium effort with Redraft's tools, limits and seeds. The adapter appends to the conversation and retains earlier tool images.

\paragraph{Sessions.}
Every object run made and reviewed all 16 iterations within the limits.
From the generator's output, a run made \RDresp\ model responses and cost \RDusd\ dollars and \RDwall\ minutes on average, and \RDkept\ of the 100 runs returned their input.
From GenIA's output, the same numbers are \RDGresp, \RDGusd\ dollars, \RDGwall\ minutes and \RDGkept\ runs.
In Redraft from the generator's output, the history keeps the last four tool images, so dropping the oldest one changes the prompt's prefix.
As a result, 47\% of input tokens were read from the prompt cache, and 87\% of the API cost comes from input tokens not read from the cache.

\paragraph{Decoder fidelity.}
On 20 objects, decoded voxels have IoU 0.93 with the edited structure after deleting or moving a box containing 5--15\% of occupied cells, versus 0.92 without an edit.
The unedited surface moves by 3.9\,mm at the 95th percentile.

\paragraph{Rooms.}
Redraft receives each room's chunks ranked by depth-fit residual, the fraction of confident observed pixels per chunk whose rendered and estimated depths differ by more than 5\,cm.

\section{Reach and resolution}%
\label{apd:appendix-sec-3}
\begin{table*}[t]
\centering
\footnotesize
\setlength{\tabcolsep}{4pt}
\begin{tabular}{@{}llccccc@{}}
\toprule
& & \multicolumn{5}{c}{error size (voxels)} \\
\cmidrule(l){3-7}
Generator, VLM & Error & 1 & 2 & 4 & 8 & 16 \\
\midrule
GenRecon, gpt-6-astra & shift & 16/30 & 18/30 & \textbf{26/30} & 24/28 & 13/15 \\
 & thinning & 7/30 & 11/30 & \textbf{22/30} & 27/30 & 25/25 \\
 & extra box & 19/30 & 15/30 & 19/30 & \textbf{25/30} & 29/30 \\
 & missing box & 14/30 & 17/30 & 19/30 & \textbf{26/30} & 24/30 \\
\midrule
GenRecon, Claude Fable 5.2 & shift & 16/30 & \textbf{22/30} & 25/30 & 27/28 & 15/15 \\
 & thinning & 11/30 & 19/30 & \textbf{25/30} & 30/30 & 25/25 \\
 & extra box & 17/30 & 17/30 & 17/30 & \textbf{23/30} & 28/30 \\
 & missing box & 17/30 & 17/30 & \textbf{29/30} & 26/30 & 28/30 \\
\midrule
GenRecon, Qwen3.8-27B & shift & 12/30 & 13/30 & 17/30 & 18/28 & 11/15 \\
 & thinning & 14/30 & 16/30 & 12/30 & 8/30 & 15/25 \\
 & extra box & 18/30 & 15/30 & 16/30 & 19/30 & 20/30 \\
 & missing box & 13/30 & 18/30 & 10/30 & 17/30 & 15/30 \\
\midrule
SAM~3D, gpt-6-astra & shift & 22/40 & \textbf{30/40} & 32/40 & 35/40 & 36/39 \\
 & thinning & \textbf{33/40} & 36/40 & 37/40 & 30/31 & 13/13 \\
 & extra box & \textbf{27/40} & 32/40 & 38/40 & 40/40 & 40/40 \\
 & missing box & \textbf{29/40} & 36/40 & 37/40 & 39/40 & 40/40 \\
\midrule
SAM~3D, F5 cost (points) & shift & \TFcostshiftOne & \TFcostshiftTwo & \TFcostshiftFour & \TFcostshiftEight & \TFcostshiftOneSix \\
 & thinning & \TFcostthinOne & \TFcostthinTwo & \TFcostthinFour & \TFcostthinEight & \TFcostthinOneSix \\
 & extra box & \TFcostextraOne & \TFcostextraTwo & \TFcostextraFour & \TFcostextraEight & \TFcostextraOneSix \\
 & missing box & \TFcostmissingOne & \TFcostmissingTwo & \TFcostmissingFour & \TFcostmissingEight & \TFcostmissingOneSix \\
\bottomrule
\end{tabular}
\caption{Controlled errors: correct picks of the ground truth over a copy with one error, out of $n$ objects. Cells with $n$ below 30 or 40 skip objects whose error does not fit the grid. Bold marks the smallest size whose 95\% Wilson interval lies above chance, as in the main paper's Tab.~5. For Qwen3.8-27B, no tested size up to 16 voxels lies above chance, so no cell is bold. The last block reports the points of F5 that each error costs on SAM~3D.}
\label{tab:acuityfull}
\end{table*}

\label{sec:app-03}
\label{app:formal}

In short, the VLM resolves errors of whole parts, about 3\,cm on SAM~3D and 5--6\,cm for a shift of the whole object.
A generator's samples differ mostly by errors within four voxels of the true surface, where the VLM is near chance.
Selection among samples therefore gains little from the VLM, while Redraft uses it on edits of whole parts.

\paragraph{Redraft as a sequential decision process.}
With the state $s_t=(S_t,M_t,\mathcal{A}_t)$ of Sec.~4 of the main paper, one iteration is
\begin{align*}
  a_t &\sim \pi(\,\cdot \mid I, M_t, \mathcal{A}_t), & S_{t+1} &= a_t(S_t),\\
  M_{t+1} &= g_\phi(S_{t+1}, O), & d_{t+1} &= R(I, M_{t+1}, M_{\mathcal{A}_t}),
\end{align*}
where $\pi$ is the VLM's edit policy, $M_{\mathcal{A}_t}$ is the last accepted mesh and $R$ is the review.
The policy may inspect and project before acting. The review can accept, draft, reject or check out iteration $k$. Accept adds $t{+}1$ to $\mathcal{A}$ and continues editing $S_{t+1}$. Draft continues editing $S_{t+1}$ without acceptance. Reject discards it. Check-out resumes editing $S_k$.
After $n$ iterations Redraft returns $M_\pi(n)=M_{\max\mathcal{A}_n}$, so $\bar Q_\pi(n)$ is defined at every $n$.
The scaling curve of the main paper's Fig.~3a is therefore one run read at its prefixes.
Best-of-$N$ draws its candidates independently from $p_\theta(S\mid O)$, whereas Redraft's proposal $q(S_{t+1}\mid S_t, O, d_{1:t})$ depends on the state and on the reviews so far.

\paragraph{Two conditions for scaling.}
By Eq.~(2) of the main paper, the gain of a method over the generator's output $M_0$ is what it reaches minus what its choice gives up:
\begin{equation*}
\ifdefined\APDmathlayout
\APDmathlayout{eq:auto-7da069977a52-1}{\bar Q_\pi(n)-\bar Q(M_0) \;=\; \underbrace{C_\pi(n)-\bar Q(M_0)}_{\text{reach}} \;-\; \underbrace{G_\pi(n)}_{\text{selection gap}} .}{\begin{aligned}
\bar Q_\pi(n)-\bar Q(M_0) \;&=\; \underbrace{C_\pi(n)-\bar Q(M_0)}_{\text{reach}} \; \\ 
&\quad{}-\; \underbrace{G_\pi(n)}_{\text{selection gap}} .
\end{aligned}}{\begin{aligned}
&\bar Q_\pi(n)-\bar Q(M_0) \; \\ 
&\quad{}=\; \underbrace{C_\pi(n)-\bar Q(M_0)}_{\text{reach}} \; \\ 
&\quad{}-\; \underbrace{G_\pi(n)}_{\text{selection gap}} .
\end{aligned}}{\begin{aligned}
&\bar Q_\pi(n) \\ 
&\quad{}-\bar Q(M_0) \; \\ 
&\quad{}=\; \underbrace{C_\pi(n)-\bar Q(M_0)}_{\text{reach}} \; \\ 
&\quad{}-\; \underbrace{G_\pi(n)}_{\text{selection gap}} .
\end{aligned}}
\else \bar Q_\pi(n)-\bar Q(M_0) \;=\; \underbrace{C_\pi(n)-\bar Q(M_0)}_{\text{reach}} \;-\; \underbrace{G_\pi(n)}_{\text{selection gap}} .
\fi
\end{equation*}
Continued scaling requires proposals to reach better structures and the score to find them. The prior's support bounds Best-of-$N$ reach. Redraft's grid and decoder allow further gains. The voxelised, decoded ground-truth surface scores 98.7. The selection gap depends on what the score resolves.

\paragraph{Resolution of a score.}
Let $Q_\tau(M)$ be the F-score of $M$ at a tolerance of $\tau$ voxels, which ignores every error within $\tau$ voxels of the true surface.
A score \emph{resolves} scale $\tau$ if it orders candidates as $Q_\tau$ does, and the \emph{oracle at tolerance $\tau$} picks $\operatorname*{arg\,max}_M Q_\tau(M)$ among the candidates.
This oracle gains exclusively from differences that the candidates show beyond $\tau$ voxels.
When an object's candidates differ solely within $\tau$ voxels, they tie under $Q_\tau$ and the oracle picks one at random, so its selection gap grows with $N$ as fast as the oracle's coverage.
Scaling selection among samples therefore requires a score that resolves the scale at which the samples differ.
An edit that changes a whole part requires a score that resolves at the scale of that part.

\paragraph{The resolution of the VLM on GenRecon.}
Both scales were measured in the GenRecon study that supplied the trained verifier, using 200 objects with 256 corrector samples each and one-voxel structure F1. At the median 13\,mm voxel size, four voxels approximate F5's 5\,cm. From 4 to 256 samples the tolerance-four oracle rises from 67.1 to 72.7. The tolerance-six oracle ends below agreement (67.6 versus 68.5). The exact oracle reaches 83.3.
Three measurements place gpt-6-astra's GenRecon resolution at four voxels or coarser. (i)~Given the input image, the VLM chooses between ground truth and a copy with one error of known type and size (\cref{tab:acuityfull}). gpt-6-astra reliably detects four-voxel whole-object shifts or thinning and eight-voxel extra or missing boxes. Claude Fable 5.2 resolves equally fine or finer errors (\TFpoolgenreconfableFiveTwo\% versus \TFpoolgenreconastra\% across trials). Qwen3.8-27B resolves none up to 16 voxels (\TFpoolgenreconqwen\%), consistent with its Redraft loss.
(ii)~At 512 pixels across the input, the median bounding cube spans 189 pixels, about three per voxel. (iii)~Four-way corrector choices depend measurably on errors five to eight voxels from the true surface, with no measurable dependence within four. Errors two voxels away account for 47\% and those three to four voxels away for 29\%. Pairwise accuracy follows the tolerance-eight oracle.

\paragraph{The resolution of the VLM on SAM~3D.}
On 40 SAM~3D objects, the frozen second stage decoded each structure for the same test using the main paper's judge and views. With median edited-grid voxels of 30\,mm, thresholds are finer in voxels (\cref{tab:acuityfull}). The VLM resolves two-voxel shifts and one-voxel thinning, extra or missing boxes (\TFpoolsamThreedastra\% across trials). Both generators' shift thresholds are about 5--6\,cm. SAM~3D local resolution is about 3\,cm.
Detection differs from the F5 penalty. Extra or missing boxes of one or two voxels cost no F5 (\TFcostextraOne\ points) yet are detected in 27 to 36 of 40 cases. One-voxel whole-object shifts cost \TFcostshiftOne\ points and are detected in 22 of 40. Reliable shift detection starts at two voxels (\TFcostshiftTwo\ points).
In real samples, 77\% of error voxels per sample lie within four voxels of the true surface on average (76\% on GenRecon). The judge matches the tolerance-six oracle in quality (F5 \TFesixf\ against \TFsimsixf). Individual choices agree most often (59\%) with the exact oracle, which sees every error. The judge is near chance on most pairs, without a sharp scale cutoff.

\paragraph{Consequence for selection and for Redraft.}
Generator samples differ mostly in small, dispersed surface errors. Pairwise agreement with ground truth is 51\% for differences below two points of F5, 52\% for two to five and 65\% for more than ten. More comparisons do not improve agreement (\cref{app:ablations}). Redraft uses the same VLM to add, delete or move whole parts and review them against the image at a scale it resolves. The lamp shade edits in the main paper's Fig.~2 remove 862 occupied cells and add 592. Gains over methods without a VLM are clear at 5\,cm and smaller at 2\,cm (main paper, Tab.~2).

\section{Cost ledger}%
\label{apd:appendix-sec-4}
\begin{table*}[t]
\centering
\small
\begin{tabular}{@{}lrr@{}}
\toprule
Method (SAGE, 100 objects) & GPU s / object$\downarrow$ & API \$ / object$\downarrow$ \\
\midrule
SAM~3D output & \SECsingle & 0 \\
Best-of-16 (any score without a VLM), noise search & \SECbonobs & 0 \\
VLM input + Best-of-16 & \SECinsel & \USDinsel \\
GenIA, $K=0$ / 100 / 200 & \SECgeniakz\ / \SECgeniakozz\ / \SECgeniaktzz & 0 \\
GenIA + Best-of-16 & \SECgbonfail & 0 \\
Redraft from the generator's output & \GPURD\ (\GPUUPRD) & \RDusd \\
Redraft from GenIA & \GPURDG\ (\GPUUPRDG) & \RDGusd \\
Redraft with Claude Fable 5.2 & -- & \FBusd \\
Hunyuan3D-2 output / Best-of-16 & \SEChsingle\ / \SEChbonobs & 0 \\
\midrule
GenRecon room (30 rooms) & GPU min / room$\downarrow$ & API \$ / room$\downarrow$ \\
\midrule
GenRecon output / + learned corrector & \GPUMroomsingle\ / \GPUMroomctx & 0 \\
Best-of-16 per object / per chunk & \GPUMroomobj\ / \GPUMroomchunk & 0 \\
Redraft & \GPUMroomrd & \USDroom \\
\bottomrule
\end{tabular}
\caption{Cost per object and per room, from the run logs. GPU time includes setup and failed attempts. Redraft counts the starting output, decoder startup (\SETUPRD\ s) and 16 decodings (\DECRD\ s). Bracketed upper bounds count rendering wall time as GPU time. Gateway-reported tokens use gpt-6-astra's list rates of 10 and 50 dollars per million input and output tokens, respectively, and an unofficial rate of 1 dollar per million cached input tokens. Costs exclude unreported cache writes. The two Redraft rows above Claude Fable 5.2 use gpt-6-astra. Claude Fable 5.2 used the adapted prompt on all 100 objects, with Anthropic list prices and no separate GPU log.}
\label{tab:cost}
\end{table*}

\label{sec:app-04}
\label{app:cost}

\Cref{tab:cost} gives per-object and per-room GPU time and API dollars for the main methods. Judge costs appear in \cref{fig:costcurve} and \cref{app:ablations}. \cref{fig:costcurve} plots quality against API dollars.

\section{Additional results}%
\label{apd:appendix-sec-5}

\label{sec:app-05}
\label{app:extra}

The results follow the order of the main paper's Sec.~5.

\subsection{Scaling on objects}%
\label{apd:appendix-sec-6}
\begin{table*}[t]
\centering
\footnotesize
\setlength{\tabcolsep}{4pt}
\begin{tabular}{@{}rccccccc@{}}
\toprule
& \multicolumn{2}{c}{Best-of-$n$, depth fit} & \multicolumn{3}{c}{Redraft after $n$} & \multicolumn{2}{c}{Redraft after $n$ $-$ method at 16 calls} \\
\cmidrule(lr){2-3}\cmidrule(lr){4-6}\cmidrule(l){7-8}
$n$ & returned$\uparrow$ & oracle$\uparrow$ & returned$\uparrow$ & coverage$\uparrow$ & API \$$\downarrow$ & Best-of-16, depth & GenIA + Best-of-16, agr. \\
\midrule
\BUDGETROWS
\bottomrule
\end{tabular}
\caption{Full-surface F5 (\%) on the 100 objects at every budget $n$. The oracle picks the best of the generator's output and $n$ samples by ground truth, and Best-of-$n$ was run at $n$ = 1, 2, 4, 8 and 16. Coverage is the best mesh Redraft has decoded so far, and API dollars are its mean API cost so far. A dash marks a budget at which Best-of-$n$ was not run. Redraft's values below 16 are prefixes of the 16-iteration runs. Differences are paired, with 95\% room-cluster intervals.}
\label{tab:budgetvals}
\end{table*}

\label{app:scaling}

\begin{figure}[t]
\centering
\includegraphics[width=\linewidth]{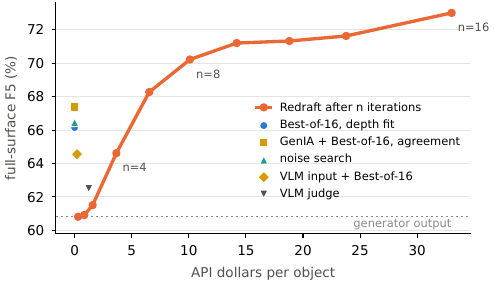}
\caption{\textbf{Quality against API cost.} Full-surface F5 on the 100 objects against API dollars per object, for Redraft after $n$ iterations (prefixes of the 16-iteration runs) and for the methods at 16 generator calls. Methods without a VLM make no API call but spend GPU time (\cref{tab:cost}), and VLM input selection and the knockout judge cost \USDinsel\ and \USDjudge\ dollars per object. After six iterations, Redraft is level with the strongest method without a VLM.}
\label{fig:costcurve}
\end{figure}

\paragraph{Scaling curves.}
\Cref{tab:budgetvals} gives each budget's values from the main paper's Fig.~3a and c and Redraft's paired differences from two 16-call baselines, Best-of-16 by depth fit and GenIA + Best-of-16 by agreement, the strongest method without a VLM. \Cref{fig:costcurve} plots these values against API dollars alongside the 16-call methods.

\paragraph{Resampling to 64 samples.}
For the main paper's Fig.~3c, we drew 48 more SAM~3D samples per object, continuing the seed sequence of Best-of-16.
They use the same frozen decoder, depth-fit score and evaluation, and every mesh was sealed before its ground truth was read.
Over the generator's output and the first $N$ samples, the ground-truth oracle reaches 73.7, 74.1, 75.2 and 75.8 at $N$ = 24, 32, 48 and 64, a gain of $+3.3$ $[+2.3, +4.3]$ from 16 to 64.
Depth fit returns 65.9, 65.5, 65.6 and 65.2 at the same $N$, so its selection gap grows from 6.4 at 16 to 10.6 at 64.
Redraft's coverage after 16 iterations exceeds the oracle over 32 samples by $+5.5$ $[+2.6, +8.5]$, and what Redraft returns is $+7.8$ $[+4.7, +11.0]$ above depth fit over 64 samples.

\paragraph{Noise search.}
Noise search perturbs all initial SAM~3D first-stage noise (shape and pose) around the best depth fit so far, shrinking the step each round. The first round uses the first four Best-of-16 seeds, matching Best-of-4 at four calls.
At 4, 8, 12 and 16 calls, it returns 65.2, 66.2, 66.3 and 66.5 on the 100 objects, while the best candidate it has decoded reaches 69.2, 71.0, 72.1 and 72.4.
Its selection gap is 6.0 at 16.
The search thus finds better candidates as often as independent sampling does, and the depth-fit score picks among them no better.

\paragraph{A budget of 32.}
We extended the main paper's 16-call generator budget to 32 for Redraft and parallel one-shot edits with Claude Fable 5.2 on its 40 Tab.~4 objects (\cref{tab:budget32}). New Redraft-Fable sessions doubled iteration, turn, tool-call, output-token and time limits. From 16 to 32 calls, gains were $+3.4$ $[+0.5, +7.6]$ and $+0.9$ $[-1.5, +3.6]$, respectively.
At 32 calls, Redraft returns 71.6 against 67.3 for depth-fit one-shot selection ($+4.3$ $[-0.8, +9.9]$). Excluding the two objects accounting for most of the gap leaves $+1.3$ $[-2.1, +4.3]$. On the 30 post-freeze objects, the 32-call gap is $+2.5$ $[-2.3, +7.2]$ and Redraft gains $+1.0$ $[-0.2, +2.2]$ from 16 to 32 calls. Best decodes within 32 calls score 78.0 for Redraft and 77.2 for one-shot edits ($+0.8$ $[-2.5, +3.8]$). As at 16 calls with gpt-6-astra, coverage is similar and returns differ.
VLM selection among one-shot edits scores 62.5 ($-4.8$ $[-9.2, -0.7]$ versus depth fit). At 16 calls, new Redraft sessions score 68.2 ($-2.6$ $[-6.4, +0.8]$ versus earlier Redraft-Fable runs on the same objects). Redraft, one-shot edits and judging cost 16.89 dollars per object combined, including 5.26 for Redraft.

\begin{table}[t]
\centering
\small
\begin{tabular}{@{}rccc@{}}
\toprule
$n$ & Redraft$\uparrow$ & \shortstack{one-shot edits,\\depth fit$\uparrow$} & \shortstack{Redraft $-$\\one-shot edits} \\
\midrule
\BUDGETTTROWS
\bottomrule
\end{tabular}
\caption{Redraft and parallel one-shot edits run to 32 generator calls with Claude Fable 5.2 on the 40 objects of the main paper's Tab.~4. Full-surface F5 (\%) after $n$ calls. The one-shot edits are picked by depth fit among the generator's output and the first $n$ edits, and Redraft's values below 32 are prefixes of the 32-iteration runs. Differences are paired, with 95\% room-cluster intervals.}
\label{tab:budget32}
\end{table}

\paragraph{Structure ceiling.}
For the ceiling, we voxelise the ground-truth surface at its true position in Redraft's $64^3$ grid (output pose, twice the generator's extent) and decode once with the frozen second stage and the same image. Redraft moves, scales, deletes or adds cells but cannot rotate them, putting orientation correction partly beyond reach. The grid contains at least 95\% of ground truth for 88 objects.
Because parts of many objects fall outside SAM~3D's own grid, the ceiling in that grid is 90.8 $[87.9, 93.4]$, which is $+17.8$ $[+12.4, +23.7]$ above Redraft.
The doubled grid alone does not explain the gains. On \ALnctrl\ SAGE objects, SAM~3D's output decoded in it without edits is level with the output (\ALnc), and Redraft leads that decode by \ALrnc. On SA-3DAO, Redraft leads SAM~3D's output decoded in that grid without edits by \SAdcn\ in the camera frame (\cref{app:objects}), and on TRELLIS.2, whose grid is not enlarged, Redraft exceeds depth-fit Best-of-16 by $+23.6$ $[+15.2, +31.7]$ (\cref{tab:trellis}).

\subsection{Objects and real photographs}%
\label{apd:appendix-sec-7}
\begin{table*}[t]
\centering
\footnotesize
\setlength{\tabcolsep}{3pt}
\begin{tabular}{@{}lccccc@{}}
\toprule
& \multicolumn{2}{c}{camera frame, F@5\%} & rigid & \multicolumn{2}{c}{shape protocol} \\
\cmidrule(lr){2-3}\cmidrule(l){5-6}
Method & F$\uparrow$ & Redraft $-$ method & F@5\%$\uparrow$ & F@5\%$\uparrow$ & F@1\%$\uparrow$ \\
\midrule
\SABASEROWS
\bottomrule
\end{tabular}
\caption{Methods without a VLM on SA-3DAO, on the 93 objects with a dataset pose. F@$x$ counts distances below $x$ times half the ground truth's longest side. Differences are paired, with 95\% intervals from an object bootstrap.}
\label{tab:sa3daobase}
\end{table*}

\label{app:objects}

\paragraph{GenIA's refinement.}
We ran GenIA from the same SAM~3D state with $K$ = 0, 25, 50, 100 and 200 refinement iterations.
Even at $K = 0$, GenIA runs its own pose and appearance stages.
Full-surface F5 is \GKzero, \GKtwentyfive, \GKfifty, \GKhundred\ and \GKtwohundred, so none of the longer refinements scores above $K = 0$.
GenIA + Best-of-16 in the main paper uses $K = 100$.

\paragraph{Repeated runs.}
The 20 objects of the repeated runs are the first four per category group by SHA-256 of \texttt{repeat-20261113:} and the object identifier, from 15 rooms.
They start at 66.4, higher than the panel's 60.8.
The first and the second run return 80.1 and 81.7 (correlation 0.94), $+13.6$ $[+7.0, +20.9]$ and $+15.3$ $[+8.2, +23.0]$ above the start.
Large differences arise when one run accepts an edit that the other does not.
Decoding the first run's accepted structures again in a new process leaves F5 practically unchanged, so the spread comes from the VLM's trajectory rather than from the decoder.

\paragraph{Real photographs (SA-3DAO).}
Redraft improves camera-frame placement and extent on photographs. The doubled grid lowers normalised shape scores. Under the shape protocol of the main paper's Sec.~6, Redraft is on par with SAM~3D's output at F@5\% (\SAdv) and lower at the official F@1\% (\SAdvo). The unedited decode loses as much (Redraft minus unedited decode, \SAdvon).
On 100 public SA-3DAO objects, Redraft-Fable used the same tools, budget and seeds, starting from SAM~3D's output with the benchmark mask and estimated depth. As on SAGE, the grid spanned twice the initial bounding box. Nine API-disconnected runs resumed from their last state as prespecified. We stored all outputs before scoring. All three scores count distances below $x$ times half the longest ground-truth side at F@$x$. Camera-frame scoring uses the 93 available dataset poses. Rigid scoring aligns the meshes rigidly. SA-3DAO shape scoring first normalises each to its bounding box, then aligns them (official F@1\%).
On the 93 posed objects, camera-frame F@5\% is \SAcO, \SAcN\ and \SAcR\ for SAM~3D's output, its unedited decode and Redraft, respectively (Redraft minus each baseline, \SAdc\ and \SAdcn). Rigid alignment gives \SArO, \SArN\ and \SArR\ (Redraft minus output, \SAdr\ points). The unedited decode shares Redraft's doubled grid and voxel size and its shape loss. Their shape-score differences (Redraft minus unedited) are \SAdvn\ at F@5\% and \SAdvon\ at F@1\%.
Across all 100 objects, shape scores in the same order are \SAvO, \SAvN\ and \SAvR\ (\SAdv) at F@5\% and \SAvoO, \SAvoN\ and \SAvoR\ (\SAdvo) at F@1\%. On the 48 posed objects also run with gpt-6-astra, camera-frame scores are on par (Fable minus gpt-6-astra, \SAdfa).

\Cref{tab:sa3daobase} gives all applicable non-VLM baselines' scores on the 93 posed objects (16 samples per object per selection). Redraft's camera-frame mean ranks highest, significantly above noise search, Best-of-16 and GenIA + Best-of-16 (both under depth fit, agreement or the verifier). Its lead over GenIA ($K = 0$) is $+2.9$ $[-0.1, +6.3]$, an interval spanning zero. Resizing lowers GenIA's rigid score. The doubled grid reduces shape fidelity for Redraft and the unedited decode, both below every selection. Depth fit tends to favour the many objects GenIA enlarges, leaving longer refinement and GenIA + Best-of-16 at or below GenIA with $K = 0$.

\paragraph{A second generator.}
TRELLIS.2~\cite{xiang2025trellis2} decodes meshes from generated sparse structures. Its 512-pixel pipeline used TRELLIS.2-4B weights and the same masked inputs on the 40 objects of the main paper's Tab.~4. Hunyuan3D-2 baseline registration placed outputs in the camera frame before similarity fitting to estimated depth. Claude Fable 5.2 edited the $64^3$ structure with Redraft-Fable's instruction, tools, budget and seeds for frozen second-stage decoding. The grid is not enlarged because TRELLIS.2 normalises objects to a unit cube.
\Cref{tab:trellis} compares it with SAM~3D on the same objects. On small crops, TRELLIS.2's first stage often produces slabs or blobs. Its output scores 25.4 against SAM~3D's 61.5. Redraft reaches 65.2, exceeding depth-fit Best-of-16 by $+23.6$ $[+15.2, +31.7]$ and ground-truth selection among 17 samples by $+9.4$ $[+2.3, +16.5]$. Its difference from Redraft on SAM~3D is $-5.6$ $[-10.6, -1.0]$. Five pilots were scored before the placement code changed. Redraft exceeds depth-fit Best-of-16 by $+21.0$ $[+12.6, +28.9]$ on the other 35 objects and $+18.9$ $[+9.6, +27.9]$ on the 30 post-freeze objects.

\begin{table}[t]
\centering
\small
\begin{tabular}{@{}lcc@{}}
\toprule
Method & TRELLIS.2$\uparrow$ & SAM~3D$\uparrow$ \\
\midrule
\TRELLISROWS
\bottomrule
\end{tabular}
\caption{Two editable generators on the 40 objects of the main paper's Tab.~4. Full-surface F5 (\%). Best-of-16 and the oracle choose among the generator's output and 16 samples, the oracle by ground truth.}
\label{tab:trellis}
\end{table}

\subsection{Rooms}%
\label{apd:appendix-sec-8}

\label{app:rooms}

\begin{figure}[t]
\centering
\includegraphics[width=\linewidth]{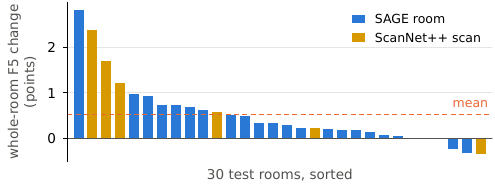}
\caption{\textbf{Room test set.} Change of whole-room F5 from GenRecon's output to Redraft in each of the 30 test rooms, sorted with a dashed line at the mean. Examples appear in the main paper's Fig.~5.}
\label{fig:roompanel}
\end{figure}

\paragraph{Room test set.}
GenRecon's learned corrector resamples each object detected in the 16 input views in chunk context. Per-object selection scores 16 candidates before decoding each chunk once. Joint selection and the oracles decode all 16 candidates (16 decodings per chunk versus Redraft's 16 per room). Selecting one candidate per chunk by agreement, depth fit or verifier gives whole-room F5 of 66.2, 66.3 or 65.9, respectively. Redecoding the room structure changes F5 by $-0.1$ $[-0.2, +0.1]$. Corrector losses thus reflect candidates that often add floating slabs or poles inside object boxes.
Redraft averaged 4.5 changed chunks per room. Four of 30 runs reached the dollar threshold, with mean cost across the 30 rooms of 39.9 dollars. \cref{fig:roompanel} gives per-room F5 changes. Completions absent from ScanNet++'s scanned ground truth reduce precision and keep F5 low. The experimenter saw one room's baseline score before Redraft runs and the non-VLM room baseline summary during them. Settings, room list and assembly rules remained fixed.

\paragraph{Shell edits.}
In ``+ shell edits, Fable'' (main paper, Tab.~3), each chunk's shell (walls, floor and ceiling) and objects are editable separately. Only the edited structure is re-decoded. Claude Fable 5.2 uses Redraft's room-adapted instruction, 16-decoding room budget and seed schedule. Shell edits occupy 60\% of iterations. API cost is \RJusd\ dollars per room. We scored two pilots first, one SAGE room and one ScanNet++ scan. Every SAGE pilot wall edit lowered F5. SAGE ground-truth walls are closed boxes 10\,cm thick whose outer faces no input view sees. Before the remaining 28 runs, we therefore fixed visible-surface F5 using whole-room precision and recall over ground-truth samples visible in any input view. We report this and whole-room F5 for all 30 rooms.

Including shell edits raises visible-surface F5 by 2.2 points $[+1.0, +3.5]$ across 30 rooms, from 70.3 to 72.4. Object F5 rises by 2.0 points $[+1.1, +2.9]$ and shell scores by 0.6 $[-1.5, +2.8]$. Input views miss 50\% of ground-truth samples. On SAGE, their recall at 5\,cm falls by 2.6 points $[-5.4, -0.2]$. With scanned surfaces as ground truth, whole-room F5 gains 3.5 points across six scans, 14.4 on one and 1.3 on average on the other five. This sample is too small for a reliable interval.
The Fable run's whole-room F5 is $+0.4$ $[-0.9, +1.8]$ above object-editing Redraft with gpt-6-astra.
The returned F5 rises with the budget over all rooms (main paper's Fig.~6) and on the scans.
On SAGE, visible-surface F5 keeps rising, while the whole-room score peaks after 8 iterations at 78.7 and ends at 78.3.
The best draft of a run ends 1.3 points above the returned one.
We handpicked both pilots, a SAGE room and the smallest scan. As in object runs, Fable's request-size guard dropped early screenshots, 36 times across 27 of 30 runs. After a gateway outage interrupted 11 runs, we discarded partial results and restarted from scratch with the same seeds. An independent agent recomputed every score, aggregate, cost and seed from per-room records.

\paragraph{Shell resampling.}
The Shell rows (main paper, Tab.~3) select by depth fit among GenRecon's shell and 16 additional decodes per chunk across all 30 rooms. Depth fit recovers little of ground-truth selection's +4.4 points. We first tested selection on the two nonrandom pilots with Redraft's objects fixed. GenRecon's shell ranked 16th and 15th of 17 candidates.
On those pilots, F5 rose from 66.4 to 71.0 on the SAGE room and from 52.5 to 57.3 on the scan, against 71.1 and 68.1 for a ground-truth choice and 59.7 and 67.0 for Fable 5.2 editing the shells.
Their gains do not carry over to the 30 rooms.

\paragraph{Inside the rooms.}
Whole-room F5 includes the unedited walls, floor and ceiling. For shell resampling, we scored objects and shell separately, labelling each prediction sample by its nearest ground-truth face. Object-only Redraft with gpt-6-astra raises object F5 from \RGObjOut\ to \RGObjRd\ (\RGdObjRd), improving \RGObjBetter\ of the 30 rooms.
Output + 16 by depth fit lowers it to \RGObjBon\ (\RGdObjBon).
Redraft leaves the shell's F5 unchanged (\RGdShellRd), and its visible-surface F5 rises by \RGdVisRd.
The split was defined after the room runs and rescores their stored outputs.

\subsection{Ablations}%
\label{apd:appendix-sec-9}
\begin{table*}[t]
\centering
\footnotesize
\setlength{\tabcolsep}{3pt}
\begin{tabular}{@{}lcccc@{}}
\toprule
& \multicolumn{2}{c}{40 objects (main paper)} & \multicolumn{2}{c}{30 objects after the freeze} \\
\cmidrule(lr){2-3}\cmidrule(l){4-5}
Variant & F5$\uparrow$ & Redraft $-$ variant & F5$\uparrow$ & Redraft $-$ variant \\
\midrule
\ABLPOSTROWS
\bottomrule
\end{tabular}
\caption{The ablations of the main paper's Tab.~4 with and without the ten development objects. F5: full-surface F-score at 5\,cm (\%). Redraft $-$ variant: paired difference with 95\% room-cluster interval, positive when the variant is worse. Open VLM: Qwen3.8-27B; other closed VLM: Claude Fable 5.2.}
\label{tab:ablpost}
\end{table*}
\begin{table*}[t]
\centering
\footnotesize
\setlength{\tabcolsep}{3pt}
\begin{tabular}{@{}lcccc@{}}
\toprule
& \multicolumn{2}{c}{40 objects} & \multicolumn{2}{c}{30 objects after the freeze} \\
\cmidrule(lr){2-3}\cmidrule(l){4-5}
Variant & F5$\uparrow$ & Redraft $-$ variant & F5$\uparrow$ & Redraft $-$ variant \\
\midrule
\MOREBASEROWS
\bottomrule
\end{tabular}
\caption{Further baselines on the 40 objects of the main paper's Tab.~4 and on the 30 of them after the freeze. F5: full-surface F-score at 5\,cm (\%). Redraft $-$ variant: paired difference with 95\% room-cluster interval, against Redraft with the VLM named in the group heading.}
\label{tab:morebase}
\end{table*}

\label{app:ablations}

Redraft requires both the VLM and the decoder.
Random edits, edits meshed without the decoder and Redraft run by an open VLM all score below it.
Each paragraph below names the rows of \cref{tab:ablpost} or \cref{tab:morebase} that it explains.

\paragraph{Without the development objects.}
The 40 objects of the main paper's Tab.~4 include the ten development objects on which Redraft's instruction and tools were set (\cref{app:protocol}).
\Cref{tab:ablpost} repeats every row on the other 30 objects, from \ABLPOSTROOMS\ rooms, with the same room-cluster bootstrap.
Redraft scores \ABLPOSTRD\ on them, and each difference is significant on the 30 objects exactly where it is on the 40.

\paragraph{Further baselines.}
\Cref{tab:morebase} adds non-VLM edits, matched-spend selection by Claude Fable 5.2, both arms of the Vision-as-Inverse-Graphics Agent (VIGA)~\cite{yin2026viga} and a larger open VLM on the same objects with and without development objects. Claude Fable 5.2 rows are paired with Redraft using that VLM.

\paragraph{VLM judge (rows ``prior samples, VLM judge'' and ``one-shot edits, VLM judge'').}
A hash orders each object's 17 candidates. The first pair's winner joins the remaining 15 in a knockout (16 comparisons). Each comparison shows the reference frame with object box and predicted mask, both overlays, mask-centred crops of the input and overlays, both silhouettes and four views per candidate. Redraft's instruction requests selection instead of editing. A hash fixes each call's display order. All 1600 answers were valid, with oracle picks on 14 of 100 objects.
As candidates grow closer, ground-truth agreement falls from 0.61 in the round of 16 to 0.48 in the final. On the 40 open-VLM objects, a second judge compares all 136 pairs of 17 candidates in both orders (272 calls) with unchanged panels, model and instruction. Copeland score selects the winner, breaking ties by total wins. The prespecified rule allowed full rounds within Redraft's 33.0 dollars. One round cost 20.9 dollars per object versus Redraft's 32.5 on this set.
The judge returns 61.4, level with the knockout ($-0.3$ $[-2.5, +1.4]$) and generator output. It scores $-2.7$ $[-5.3, -0.4]$ against depth-fit selection and worsens 9 objects. Redraft exceeds it by $+10.0$ $[+5.1, +15.0]$. Both orders agree on most pairs, but their agreed choices on close pairs barely exceed chance against ground truth. More comparisons do not help.

\paragraph{Selection at a matched spend (the four knockout and score rows of \cref{tab:morebase}).}
Claude Fable 5.2 selected among the generator output and 16 samples per object four ways, each within twice Redraft-Fable's spend. The judge's knockout cost 1.49 dollars per object, or 0.28 among the four best depth fits. The third method selected the highest mean score from 0 to 10 over three calls per candidate using Redraft's review renders (2.65). The fourth knockout rotated order across three votes per comparison (4.47).
All four score 62.4 to 64.6, with nonsignificant differences of $-1.6$ to $+0.6$ from Best-of-16 by depth fit. Redraft with the same VLM scores 6.1 to 8.3 points higher. The third method's top scores often tied. Its prespecified tiebreaker was depth fit.

\paragraph{Edits without review (row ``edits, depth fit'').}
We reran all 100 objects with Redraft's instruction, model, edit tools and budget, disabling every tool that reads decoded meshes. Two batches of 40 and 60 objects used byte-identical method files and budgets. The VLM sees the input image and, initially, the generator output overlaid and from five fixed directions. Decodings return only text reporting success, voxel counts and changes. Depth fit selects among the generator output and 16 decodings. The last state scores 70.4 and the ground-truth best 74.3. On the second batch's 60 objects, Redraft exceeds edits without review by $+2.4$ $[-0.8, +5.9]$.

\paragraph{Random edits (rows ``random edits'' and ``random whole-object moves'').}
On the 40 objects of the main paper's Tab.~4, random edits replace the VLM's one-shot edits.
Each edit draws its operation count, types and sizes from the VLM's one-shot edit distribution and uses frozen second-stage decoding. Depth fit selects among 16 independent parallel edits or retains only improvements along a sequential chain. VLM one-shot edits exceed parallel random edits by 15.0 points $[+8.3, +22.1]$ in returned score and, after 16 calls, by 9.7 points $[+4.7, +14.6]$ in coverage.
Random moves and scalings of the whole object, with sizes drawn from the VLM's whole-object transforms, were added after these results under a protocol fixed before they were run.
The VLM's edits score 9.2 points $[+6.0, +12.8]$ above them.

\paragraph{Depth-residual edits (row ``depth-residual edits'').}
For 16 iterations, depth residuals guide edits without a VLM. Each iteration compares the accepted mesh's reference-camera depth render with estimated depth at 5\,cm tolerance. It proposes adding surface cells at observed depth where the mesh is missing or behind the observation, and deleting cells along rays where it lies in front. It applies the larger edit or, if both are small, moves the whole structure by the median offset. The frozen second stage decodes each edit. Improved depth fit retains the edit, otherwise it rolls back.
It returns 63.9, and Redraft is $+7.4$ $[+1.9, +13.2]$ above it.
It raises visible-surface F5 over the generator's output by $+9.3$ $[+3.1, +15.2]$ but full-surface F5 by $+2.4$ $[-1.4, +5.4]$, since it fills in the surface the camera sees.
It is $+12.6$ $[+8.1, +17.3]$ above the sequential random edits and $-2.9$ $[-6.6, +0.4]$ below the VLM's edits without review.

\paragraph{Edits meshed directly (row ``edits meshed directly'').}
On 40 objects from 25 rooms, we reran Redraft with the same instruction, model, tools, budget, review and seeds. Each iteration replaced frozen second-stage decoding with half-voxel Gaussian smoothing and marching cubes on the edited $64^3$ structure, running on CPU without generator calls. This worsened 6 of 40 objects against 2 for Redraft. The VLM accepted a directly meshed state in 23 of 40 runs. The other 17 returned the generator output.
After a gateway outage, five objects did not receive one recovery attempt that the protocol allowed.
Under the least favourable reading of these objects, Redraft's lead over this variant remains significant.

\paragraph{An existing VLM agent (rows ``agent editing the output'' and ``agent from depth points'').}
VIGA writes and runs Blender code to build a scene and checks the renders with a second VLM agent.
We ran its released code with Claude Fable 5.2 behind the adapter of Redraft-Fable and with Redraft's limits on requests, dollars and time.
Its camera is the input camera with the input intrinsics, and it receives the input image and a copy with the object highlighted.
It was run in two ways: editing SAM~3D's output, and building the object from the masked depth points, as VIGA builds from an empty scene.
Claude Fable 5.2 refused requests whose code tool has a field for the model's reasoning as text, so we removed this field from the tool's schema and changed nothing else.
Editing the output, VIGA scores 55.2 ($-6.3$ $[-11.4, -1.9]$ against output). Redraft with the same VLM exceeds it by $+15.6$ $[+9.6, +22.0]$. VIGA stops itself before any limit, averaging 6.3 requests and 0.25 dollars per object. It deletes and rebuilds 17 meshes from simple solids (mean F5 change $-17.5$ points), moves or scales 14 ($+3.1$) and runs no code on 9. From depth points it scores 59.5 ($-2.0$ $[-8.2, +3.8]$ against output).
GATOR~\cite{gator2026} and Coarse3D~\cite{wang2026coarse3d} had not released code at the time of these runs.

\paragraph{Input selection.}
On all 100 objects, a VLM chose SAM~3D's conditioning view, mask and crop in at most three calls before the same depth-fit Best-of-16, at \USDinsel\ dollars per object. F5 fell from 69.4 to 59.4 on the first 20 hash-drawn objects ($-10.0$ $[-21.7, +0.4]$) and changed little on the other 80 ($+0.5$ $[-4.6, +4.8]$). Wrong-instance selections caused the largest losses, scoring all 17 candidates zero by depth fit and defaulting to the first. Uncropped views of the whole object gave the largest gains.

\paragraph{Second VLM (row ``other closed VLM'').}
Claude Fable 5.2 ran Redraft on the 20 repeated-run objects and 20 further test objects drawn by hash, four per category group, without scores, ground truth or images. Instruction, tools, budget and seeds stayed frozen. Only the adapter changed to append-only conversations retaining every reasoning block. Full-surface F5 was on par with gpt-6-astra on repeated (82.0 versus 80.1) and new objects (64.9 versus 63.8).
With the untuned instruction, 19 of 20 new runs exhausted turns or output tokens before the iteration budget (median 9 of 16 iterations). Most turns kept the accepted state without tool calls. Most gains came early. Adaptation on the 20 repeated objects removed two early exits, explained scoring and requested all 16 iterations at medium effort with unchanged tools, budget and seeds. On all 100 objects, adapted Claude Fable 5.2 scored 72.5, on par with gpt-6-astra's 73.0. The main paper's ``other closed VLM'' row (Tab.~4) scores 70.8 on 40 objects. Scores were also on par on the 80 outside adaptation ($-1.2$).

\paragraph{Open VLM: Qwen3.8-27B (row ``open VLM'').}
Qwen3.8-27B ran Redraft on 40 objects with official FP8 weights served by vLLM on one GPU beside the decoder, using the same append-only adapter and frozen instruction, tools, budget and seeds. In two off-set trials, xhigh, medium and low thinking levels each exhausted the frozen output budget, so a prespecified rule selected non-thinking mode. On the evaluation objects, generator output scored 61.5, depth-fit Best-of-16 64.1 and gpt-6-astra Redraft 71.4.
Runs completed a median of 4 iterations. Mostly repeating one call, 22 of 40 reached the turn limit. About half of accepted iterations improved on the accepted state. Returned minus best decoded mesh was $-9.0$ $[-13.7, -4.9]$. Qwen3.8-27B Redraft scored 54.1 ($-9.9$ $[-15.7, -4.0]$ against depth-fit Best-of-16) and worsened 13 objects against 2 for gpt-6-astra.
\paragraph{VLM3D-style guidance with Qwen3.8-27B.}
VLM3D's test-time guidance~\cite{bai2026vlm3d} scores renders against a prompt for text-to-3D. Our adaptation uses Qwen3.8-27B weights to judge whether renders match the input image. At ten of SAM~3D's 25 structure-stage flow steps, we render the predicted structure from the reference view and from $\pm 70^\circ$ about the vertical axis. We backpropagate the VLM's yes/no log-odds given the image and renders to the structure latent, then decode the best of 16 guided samples by final log-odds.
The adaptation returns 61.4, $-2.7$ $[-5.8, +0.3]$ against Best-of-16 by depth fit, and Redraft with Qwen3.8-27B scores $-7.3$ $[-13.4, -1.5]$ below it.
Redraft with this VLM takes 316 GPU seconds per object, against 649 for the guidance.

\paragraph{Larger open VLM: Step-3.7-Flash (\cref{tab:morebase}).}
Step-3.7-Flash ran Redraft on the same 40 objects with unchanged adapter, instruction, tools, budget and seeds. With official NVFP4 weights, this mixture of experts was the largest open image- and tool-capable model fitting on two GPUs, one shared with the decoder. Thinking cannot be turned off, and every level exhausted the output budget in two trials, so the prespecified rule chose the lowest. Runs averaged 6.1 iterations, with 35 of 40 exhausting output tokens.
Coverage reaches 63.6 ($+2.1$ $[+0.4, +4.1]$ above output). Of 84 accepted iterations, 18 improved on the accepted state. The model returns 45.0 ($-16.5$ $[-23.3, -10.1]$ against output and $-9.1$ $[-16.2, -2.7]$ against Qwen3.8-27B) and worsens 22 objects. It identifies ground truth in 53.1\% of GenRecon controlled-error trials, level with Qwen3.8-27B ($+1.7$ $[-4.5, +8.1]$). Accuracy on 763 SAM~3D trials is 68.5\% against gpt-6-astra's 86.8\% ($-18.2$ $[-22.1, -13.9]$).
Redecoding gave the two VLMs different decodes of identical test structures. Five included runs lost decodings to memory errors on the shared server GPU. Rerunning them with a dedicated decoder GPU gives $-14.8$ $[-21.3, -8.8]$ against output.

\paragraph{Which VLMs gain.}
\Cref{tab:vlms} compares each VLM's Redraft gain with its GenRecon controlled-error accuracy. The two VLMs well above chance (50\%) raise F5 by about nine points. The two near chance lower it. Four models cannot establish a general trend, but their ordering is consistent with Redraft gaining when the VLM resolves the errors it edits (\cref{app:formal}).

\begin{table}[t]
\centering
\small
\begin{tabular}{@{}lcc@{}}
\toprule
VLM & \shortstack{controlled errors,\\correct (\%)$\uparrow$} & \shortstack{Redraft $-$\\output, F5} \\
\midrule
\VLMROWS
\bottomrule
\end{tabular}
\caption{Redraft with four VLMs on the 40 objects of the main paper's Tab.~4. Controlled errors: share of the 578 GenRecon trials of \cref{tab:acuityfull} in which the VLM picks the ground truth. Redraft $-$ output: paired full-surface F5 difference to the generator's output, with 95\% room-cluster interval.}
\label{tab:vlms}
\end{table}

\subsection{Further checks}%
\label{apd:appendix-sec-10}

\label{app:added}

Three further checks compare Redraft with parallel edits on all 100 objects, run it in the generator's own grid and score the stored meshes after alignment.

\paragraph{One-shot edits on all 100 objects.}
The parallel counterpart in the main paper's Tab.~4 spends the 16 calls on independent one-shot edits of SAM~3D's output with gpt-6-astra, picked by depth fit or by the VLM judge (\cref{app:ablations}).
We ran it on the other 60 objects with the same instruction, tools, seeds and judge (\cref{tab:oneshot100}).
On all 100 objects, Redraft is \OSdD\ above the depth-fit pick (\OSdepth) and \OSdJ\ above the judge's (\OSjudge), as on the 40 objects of Tab.~4.
It scores above the judge's pick on \OSbJ\ objects and below it on \OSwJ.
On the 90 objects after the freeze, the two differences are \OSdDp\ and \OSdJp.
The best meshes decoded within 16 calls are level (\OSdC), so the two methods differ in what they return rather than in what they reach.
Picked by depth fit, the one-shot edits lead at small budgets and level off after four calls. Redraft draws level at 12.
On the 60 new objects, one of the 960 edits left no decoded state and counts as a failed call. The edits cost \OSusd\ dollars per object and the judge \OSjusd.

\begin{table}[t]
\centering
\footnotesize
\begin{tabular}{@{}rcccc@{}}
\toprule
& \multicolumn{2}{c}{returned} & \multicolumn{2}{c}{coverage} \\
\cmidrule(lr){2-3}\cmidrule(l){4-5}
$n$ & Redraft$\uparrow$ & one-shot, depth fit$\uparrow$ & Redraft$\uparrow$ & one-shot$\uparrow$ \\
\midrule
\ONESHOTROWS
\bottomrule
\end{tabular}
\caption{Redraft and parallel one-shot edits with gpt-6-astra on the 100 objects. Full-surface F5 (\%) after $n$ calls, starting from 60.8 at $n = 0$. The one-shot edits are picked by depth fit among the generator's output and the first $n$ edits. Coverage is the best mesh decoded so far. Redraft's values are the prefixes of \cref{tab:budgetvals}.}
\label{tab:oneshot100}
\end{table}

\paragraph{Redraft in the generator's grid.}
Without the doubled grid, Redraft gains less.
We reran it in SAM~3D's own grid, half as wide and with voxels half as large, on the 30 objects of the main paper's Tab.~4 after the freeze. Nothing else changed.
Of the 30 objects, \NGout\ have ground truth outside this grid, \NGfrac\% of the ground-truth surface on average.
Redraft returns \NGf\ there, \NGdS\ above SAM~3D's output and \NGdB\ above Best-of-16 by depth fit.
Its difference from Redraft in the doubled grid is \NGdE, and from the ground-truth oracle over 17 samples \NGdO.
Four runs stopped by an infrastructure failure resumed once within their remaining budgets. Counting only their first segments gives \NGdF\ against Best-of-16.
The runs cost \NGusd\ dollars per object.

\paragraph{Aligned scores on SAGE.}
We rescored the stored meshes of five methods on the 100 objects as on SA-3DAO (\cref{tab:sagealigned}).
Rigid scoring aligns each mesh to the ground truth by rotation and translation and keeps the 5\,cm threshold. The shape protocol normalises both meshes to their bounding boxes before aligning them, with thresholds of 5\% and 1\% of half the ground truth's longest side.
Most of Redraft's gain is in the object's placement.
Its lead over SAM~3D's output is \ALdSc\ in the camera frame and \ALdSr\ after rigid alignment. Under the shape protocol it is \ALdSv\ at F@5\% and \ALdSvo\ at F@1\%.
Rigid alignment keeps scale. GenIA + Best-of-16 by depth fit scores lowest after it (Redraft minus GenIA + Best-of-16, \ALdGr) and is level with Redraft in shape (\ALdGv\ at F@5\%).
As on SA-3DAO, the doubled grid costs shape fidelity. SAM~3D's output decoded in it without edits scores \ALnv\ against the output at F@5\% on the \ALnctrl\ objects of \cref{app:scaling}.

\begin{table}[t]
\centering
\footnotesize
\setlength{\tabcolsep}{3pt}
\begin{tabular}{@{}lcccc@{}}
\toprule
& camera & rigid & \multicolumn{2}{c}{shape protocol} \\
\cmidrule(l){4-5}
Method & F5$\uparrow$ & F5$\uparrow$ & F@5\%$\uparrow$ & F@1\%$\uparrow$ \\
\midrule
\ALIGNROWS
\bottomrule
\end{tabular}
\caption{Stored meshes of five methods on the 100 SAGE objects, scored in the camera frame as in the main paper, after rigid alignment, and under SA-3DAO's shape protocol. F-scores in \%. F@$x$ counts distances below $x$ times half the ground truth's longest side after normalisation to the bounding box.}
\label{tab:sagealigned}
\end{table}

\section{Examples}%
\label{apd:appendix-sec-11}

\label{sec:app-06}
\label{app:examples}
\Cref{fig:exsa}, \cref{fig:exsage} and \cref{fig:extrellis} use the main paper's Fig.~4 layout at a smaller scale, with objects selected by eye for a visible change among the largest gains, none from the main paper's Fig.~4 or the TRELLIS.2 pilots.
Most changes are in placement and size, above all on SA-3DAO, where the car lift and the wrench are no closer in shape to the ground truth than SAM~3D's output.
Some change parts, as when a SAGE tray becomes a wire chair or TRELLIS.2's slabs become lamps, a statue and a cabinet.
TRELLIS.2's panels are cropped around Redraft's output and the ground truth, so the slab can fill them.

\paragraph{Videos.}
The six videos in the ancillary files (\texttt{anc/}) replay Redraft sessions on SAGE objects, run with gpt-6-astra from SAM~3D's output as in the main paper's Tab.~2.
Each shows, generation by generation, the cells the edit removes and adds in the $64^3$ structure, the mesh the frozen second stage decodes, in an orbit and over the input, the VLM's review and the F5 of the mesh returned so far.
Objects 1, 64, 77, 86 and 96 are among the largest gains, and object 78, drawn at random, ends lower than SAM~3D's output. The project page (\href{https://xr-lee.github.io/redraft-demo/}{\mbox{\texttt{xr-lee.github.io/redraft-demo}}}) replays these and twelve more sessions interactively.

\label{apd:appendix-end}
\label{apd:refs-end}
\end{document}